\documentclass{article}

\usepackage[preprint]{neurips_template/neurips_2026}

\usepackage[utf8]{inputenc} 
\usepackage[T1]{fontenc}    
\usepackage{hyperref}       
\usepackage{url}            
\usepackage{booktabs}       
\usepackage{amsmath}
\usepackage{amsfonts}       
\usepackage{nicefrac}       
\usepackage{microtype}      
\usepackage{xcolor}         
\usepackage{graphicx}
\usepackage{multirow}

\usepackage{cleveref}
\DeclareMathOperator*{\argmin}{arg\,min}

\title{Splatting the Invisible: Geometry and Appearance Scene Completion from Sparse Views}

\author{%
  Wesley Khademi \\
  Oregon State University\\
  \texttt{khademiw@oregonstate.edu} \\
  \And
  Li Fuxin \\
  Oregon State University\\
  \texttt{fuxin.li@oregonstate.edu} \\
}

\begin{document}
\newcommand{\methodname}{InvisiSplat}

\maketitle

\begin{abstract}
Novel view synthesis methods such as 3D Gaussian Splatting degrade under sparse-view settings, suffering from
an inability to extrapolate beyond observed regions.
To enable high fidelity reconstruction and rendering from sparse views, inpainting of sparsely observed areas and completion of occluded regions is required. Unlike existing approaches that perform these tasks using 2D inpainting diffusion models or geometric-only 3D completion models, we propose a fully 3D scene completion framework, called InvisiSplat, that performs geometry and appearance completion directly in 3D. Our method consists of a Gaussian Splat VAE which learns a sparse point cloud latent space that predicts Gaussian Splat parameters from the latents, as well as a two-step flow model that learns to generate samples conditioned on the point cloud latents, different from other approaches that use tokens without 3D coordinates. Our flow model utilizes alternating local 3D attention and global attention, balancing the need for precise local geometry and large-scale spatial context. Across several indoor datasets, we demonstrate that our method produces $33\% - 93\%$ higher fidelity 3D geometry over prior work while attaining competitive performance on appearance metrics when compared to existing approaches.

\end{abstract}

\section{Introduction}

Every day, humans effortlessly form rich spatial imaginations of the world around them. We manipulate objects that are only partially visible, 
infer the full shape of objects that are occluded, and navigate spaces that are only partially revealed from our current viewpoint. This remarkable ability to complete geometry and appearance from sparse observations enables robust interaction with complex, cluttered environments. In contrast, current 3D reconstruction systems are largely limited to faithfully reconstructing visible parts of the scene \cite{mildenhall2021nerf, kerbl20233d, huang20242d, chen2024mvsplat, zhang2024gs, jiang2025anysplat, ziwen2025long}. 
Enabling machines to infer the invisible—to reconstruct both the underlying 3D geometry and its appearance from sparse views with large occlusions and limited sensing coverage—remains a fundamental challenge. There is some work that approaches this task as 2D video generation~\cite{zhang2025spatialcrafter,yu2025viewcrafter,cao2025mvgenmaster}, but it struggles with multi-view consistency, especially in the unseen parts.

Existing 3D completion methods, however, remain limited for this task. Semantic scene completion \cite{song2017semantic, dai2018scancomplete, li2019rgbd, chen20203d} predominantly focuses on geometry alone, predicting a complete occupancy grid of the scene. As a result, the completed scenes 
cannot directly support view synthesis or rendering tasks. On the other hand, instance-level point completion methods are typically designed for a single, isolated object with canonical alignment or category priors \cite{yu2021pointr, xiang2021snowflakenet, zhou2022seedformer, khademi2024diverse, chen2023anchorformer}. While the recent work \cite{khademipoint} extends instance-level point completion to multi-object scenes, it completes each object separately after instance segmentation, which limits the types of instances it can complete and makes it difficult to complete articulated instances that have parts that can be attached/detached. 



In this work, we propose a unified geometry and appearance scene completion framework that operates directly in 3D space. Instead of decomposing the scene into predefined object instances or predicting geometry alone, our method models the entire environment as a coherent 3D representation and jointly infers structure and appearance from sparse RGB-D observations. By reasoning natively in 3D, our framework naturally handles occlusions, viewpoint variation, and complex spatial arrangements, enabling plausible completion of large unseen regions as well as photorealistic novel view synthesis, while preserving consistency with observed regions. 

A key novelty in \methodname~is to utilize tokens on point clouds with explicit 3D coordinates to condition the generative model. This is important for preserving the partial input geometry, as well as completing large missing regions in a structurally coherent manner. Thus, we first encode the observed point cloud into a point cloud latent representation, which is used to condition a point-based flow transformer. Preserving the 3D point coordinates allowed us to alternate 3D local attention and global attention 
to capture both detailed geometric interactions as well as long-range spatial dependencies. This combination is crucial for completing large missing regions in a structurally coherent manner. Additionally, we employ loss weighting to prioritize semantically salient regions, encouraging accurate object reconstruction while maintaining global scene consistency.
Overall, our contributions are summarized as follows:
\begin{itemize}
\item We propose a unified framework for joint 3D  geometry and appearance scene completion from sparse views without instance decomposition, enabling coherent reasoning over complex multi-object environments. 
\item We propose a geometry-aware point cloud latent for conditioning our generative completion model, allowing for precise preservation of partial input geometry in completions.
\item We introduce a point-based flow transformer featuring alternating local and global attention to capture both fine-grained geometry and long-range spatial dependencies in completions.
\item We design a weighted flow-matching objective to prioritize semantically salient regions,  improving object-level realism and multi-view consistency.
\end{itemize}
Extensive experiments on 3D-Front, ScanNet++, and Replica demonstrate \textbf{33 - 93\%} improvement in geometry metrics while achieving competitive rendering performance, establishing a new state-of-the-art in 3D scene-level completion of indoor scenes.

\section{Related work}
\label{sec:related_work}

\noindent \textbf{Novel view synthesis}
Neural Radiance Fields \cite{mildenhall2021nerf} and 3D Gaussian Splatting (3DGS) \cite{kerbl20233d, huang20242d} achieve high-quality novel view synthesis from multi-view imagery, but often degrade under sparse inputs. To address this, regularization techniques \cite{niemeyer2022regnerf, yang2023freenerf, zhang2024cor, zhu2024fsgs, park2025dropgaussian} and the use of generative priors \cite{wu2024reconfusion, liu2024deceptive, wu2025difix3d+} have been proposed to reduce artifacts and better constrain geometry and appearance. However, these methods remain limited to interpolation and cannot extrapolate or complete unobserved regions.

Multi-view  \cite{gao2024cat3d, zhou2025stable} and video diffusion models \cite {bahmani2024vd3d, bahmani2025ac3d, ren2025gen3c, bai2025recammaster} have also been used for novel view synthesis. However, such approaches lack 3D geometry and often suffer from limited multi-view consistency. Other works \cite{szymanowicz2025bolt3d, liang2025wonderland, yang2025prometheus} propose to use video diffusion models for generating inputs to a large reconstruction model; however, inconsistencies in the synthesized views can lead to artifacts in the reconstruction. To improve multi-view consistency, SpatialCrafter \cite{zhang2025spatialcrafter}, MVGenMaster \cite{cao2025mvgenmaster}, and ViewCrafter \cite{yu2025viewcrafter} first build a reconstruction of the scene from input views and warp this reconstruction to test views as initialization to their inpainting diffusion models. This improves consistency in observed regions; however, consistency in newly generated, unobserved regions is still not guaranteed.

\noindent \textbf{3D scene generation}
In recent years, the generation of both 3D geometry and appearance from text and images has been well explored \cite{hong2023lrm, szymanowicz2024splatter, xu2024grm, tang2024lgm, zhang2024clay, wu2024direct3d, lan2024ga, li2025craftsman3d, xiang2025structured}, but has mostly been limited to generating single objects, which have much less complexity compared to 3D scenes where multiple objects can adopt an arbitrary configuration.  \cite{ju2024diffindscene,wu2024blockfusion,meng2025lt3sd} propose to learn diffusion models for scene-scale 3D scene generation; 
however, these works only generate 3D geometry and do not support rendering. 
To enable realistic scene generation, some works have explored generating both geometry and appearance.  L3DG \cite{roessle2024l3dg} and  Can3Tok \cite{gao2025can3tok} propose to learn a diffusion model on a latent spaces over scenes' Gaussian Splat parameters  to perform unconditional generation or text/image-to-3DGS generation.
 WorldGrow \cite{li2025worldgrow} adapts SLATs \cite{xiang2025structured} for geometry and appearance generation, but their goal is infinite world generation rather than completion. Unlike these works, our work aims to generate scene completions from partial scans of scenes.

\noindent \textbf{3D scene completion}
Recent 3D completion methods have focused on producing the complete 3D geometry of objects in scenes \cite{nie2021rfd, tang2022point, li2023ddit, khademipoint}. Alternatively, some works have proposed methods for recovering both the complete 3D geometry and appearance of objects within scenes from a single image \cite{chen2024single, ardelean2025gen3dsr, chen2025sam}. However, these approaches are typically limited to only completing objects in pre-defined categories. 

RGBD2 \cite{lei2023rgbd2} was the first to tackle geometry and appearance completion of scenes from sparse RGB-D views. Starting from an incomplete textured mesh, their method iteratively completes it by rendering and inpainting RGB-D images from novel views which are used for mesh fusion. GenRC \cite{li2024genrc} improved upon RGBD2 by performing panoramic RGB-D inpainting to enhance multi-view consistency. 
RI3D \cite{paliwal2025ri3d}, GenFusion \cite{wu2025genfusion}, and G4Splat \cite{ni2026g4splat} iteratively complete an initial 3DGS reconstruction by using 2D diffusion models to inpaint and repair rendered views to re-optimize the 3DGS scene with. 
In contrast to these works, we complete geometry and appearance directly in 3D space rather than image space, yielding stronger multi-view consistency and higher fidelity geometry.

\section{Method}
\label{sec:method}

Given a sparse set of RGB images $\{ I_{i} \}_{i=1}^{V_{sparse}}$ and corresponding depth maps $\{ D_{i} \}_{i=1}^{V_{sparse}}$ with poses $\{ T_{i} \}_{i=1}^{V_{sparse}}$, our method aims to predict the complete geometry and appearance of the scene as a set of Gaussian Splat parameters $\mathcal{G} \in \mathbb{R}^{N_{g} \times p}$, where $N_g$ is the number of Gaussians and $p$ is the number of parameters per Gaussian. Note that the difficulty of this problem lies in that both the geometry and the appearance of the occluded regions need to be generated. Prior work \cite{li2024genrc, wu2025genfusion, ni2026g4splat} usually rely on image or video diffusion models to inpaint missing regions. Because completion occurs in 2D, they usually generate nice-looking  renderings but struggle to produce images that are multi-view consistent and geometrically coherent with observed geometry. 

Different from these works, we propose to first generate \textit{sparse complete geometry}, which is a sparser point cloud with the complete geometry, and then generate features on each point of this sparse complete point cloud. These features can then be decoded into a dense point cloud with per-point Gaussian Splat parameters. This design offers several advantages: (1) reasoning about occluded regions without needing to define camera trajectories, (2) inherent multi-view geometric consistency, and (3) straightforward preservation of partial input geometry. Empirically, we have observed that this approach preserves and completes  geometry much better than video diffusion approaches. 

\begin{figure*}[!t]
\centering
\includegraphics[width=0.95\linewidth]{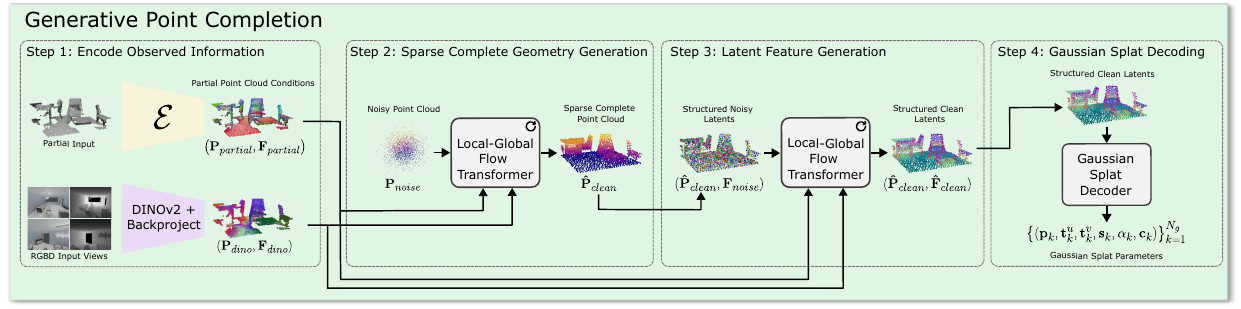}
\vspace{-0.05in}
\caption{\methodname~pipeline. Input point cloud and RGB views are encoded through our VAE encoder $\mathcal{E}$ and a DINOv2 encoder, respectively, to be used as conditions for our two-step generation model. First (Step 2), our point flow model generates the sparse complete 3D geometry from the partial conditions. Then (Step 3), our latent flow model generates per-point appearance features for the predicted geometry, which can be decoded to Gaussian Splat parameters for rendering.}
\label{fig:gen_chunk_completion_arch}
\end{figure*}

Our proposed algorithm \textit{\methodname}  consists of the following four steps (Fig.~\ref{fig:gen_chunk_completion_arch}):
\begin{enumerate}
\item Encode observed information: We utilize a point cloud encoder to obtain geometric features, and backprojected DINOv2 features from each view to obtain appearance features of the visible partial point cloud.
\item Sparse complete geometry generation: a point flow model based on our local-global flow transformer generates the complete 3D geometry of the scene as a sparse point cloud.
\item Latent feature generation: a structured latent flow model based on our local-global flow transformer generates per-point latent features on the sparse complete point cloud.
\item Decoding: A trained Gaussian splat decoder decodes the latent features on each point into predicted Gaussian splatting parameters.
\end{enumerate}

\methodname~is trained in two stages. In the first stage, we train for steps 1 and 4: namely, a point-based variational autoencoder (VAE) that takes a point cloud as input and, through an encoder-decoder process, aims to reconstruct the point cloud as well as predict per-point Gaussian parameters so that the scene can be rendered from any viewpoint. This VAE has a point cloud latent with 3D coordinates and a feature vector for every point, which is used to condition the flow models for scene completion in the second stage, different from prior work that condition with implicit tokens or images. 

In the second stage, we train for steps 2 and 3: first a point flow model to generate the sparse complete geometry conditioned on the point cloud latent that was encoded from partial views. From the sparse complete geometry, a second structured latent flow model generates per-point latent features, which are decoded with the VAE decoder to predict splatting parameters during inference time (Fig.~\ref{fig:gen_chunk_completion_arch}).



\subsection{Gaussian Splat VAE}
\begin{figure*}[!t]
\centering
\includegraphics[width=0.95\linewidth]{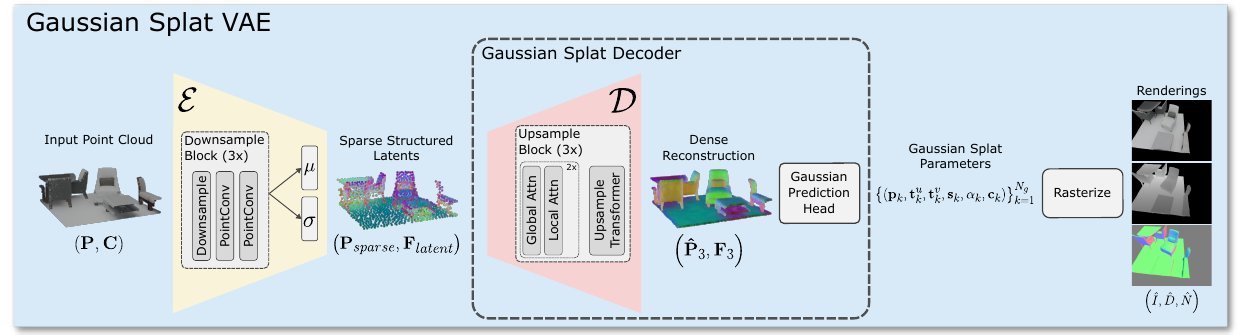}
\vskip -0.03in
\caption{VAE Pretraining of Feedforward Gaussian Splatting}
\vskip -0.06in
\label{fig:gsvae_arch}
\end{figure*}

The goal of our Gaussian Splat VAE (Fig.~\ref{fig:gsvae_arch}) is to learn a structured latent space that can be decoded to Gaussian Splat parameters, from which we can train a generative model to sample. 
We design our VAE to be trained directly from posed RGB-D data, as opposed to optimizing per-scene 3DGS representations as done in \cite{roessle2024l3dg, gao2025can3tok} because of much better scalability. While our scene completion framework takes sparse RGB-D inputs, our VAE is trained from a dense set of posed RGB-D images  $\{ (I_{i}, D_{i}, T_{i}) \}_{i=1}^{V_{dense}}$, since during inference the decoder needs to render   \textbf{completed} point clouds (Step 4). These dense views are lifted to 3D to produce a point cloud with points $\mathbf{P}$ and colors $\mathbf{C}$ from which our VAE decodes a set of Gaussian Splat parameters $\mathcal{G}$ and renders them for training. 

\noindent \textbf{Encoder}
\label{sec:encoder}
We design our encoder $\mathcal{E}$ to produce sparse structured latents 
from our input point cloud, $(\mathbf{P}_{sparse}, \mathbf{F}_{latent}) = \mathcal{E}(\mathbf{P}, \mathbf{C})$,  where $\mathbf{P}_{sparse} \in \mathbb{R}^{N_{sparse} \times 3}$ is a coarse representation of $\mathbf{P}$ and $\mathbf{F}_{latent} \in \mathbb{R}^{N_{sparse} \times d}$ are the corresponding per-point features. Our encoder is based on \cite{khademipoint}, which consists of a series of downsampling layers and PointConv \cite{wu2019pointconv} layers to interpolate and aggregate point features. The mean $\mathbf{\mu}$ and standard deviation $\mathbf{\sigma}$ are predicted by two linear layers from the final downsampled per-point features, forming a Gaussian distribution from which the features $\mathbf{F}_{latent}$ are sampled. 
A standard KL term for VAEs is added to our loss to encourage a compact latent space.

\noindent \textbf{Decoder}
\label{sec:decoder}
We introduce a decoder $\mathcal{D}$ that aims to reconstruct a dense featurized point cloud from sparse structured latents,  $(\mathbf{\hat{P}}_{3}, \mathbf{F}_{3}) = \mathcal{D}(\mathbf{P}_{sparse}, \mathbf{F}_{latent})$, where $\mathbf{\hat{P}}_{3} \in \mathbb{R}^{N_{dense} \times 3}$ is a dense reconstruction of our input point cloud $\mathbf{P}$ and $\mathbf{F}_{3} \in \mathbb{R}^{N_{dense} \times C}$ are its corresponding per-point features. Our decoder  progressively upsamples our sparse structured latents through a series of $3$ upsampling blocks. In each upsampling block, features are processed by alternating global and local attention layers before both points and features are upsampled by a factor $r$ using an Upsample Transformer from~\cite{zhou2022seedformer}. 
To supervise our reconstructions, we use the Chamfer distance (CD) loss:
{\small
\begin{equation}
    \label{eq:cd_recon}
    \mathcal{L}_{recon} = 
    \sum_{i=1}^{3} CD(\mathbf{\hat{P}}_{i}, \mathbf{P}_{i})
\end{equation}
}
where $\mathbf{\hat{P}}_{i}$ is the reconstruction at each level of the decoder and $\mathbf{P}_{i}$ is the input point cloud $\mathbf{P}$ resampled to the same number of points as the reconstruction $\mathbf{\hat{P}}_{i}$. 

\noindent \textbf{Gaussian Prediction Head}
To recover appearance, we decode a set of Gaussians $\mathcal{G} \in \mathbb{R}^{N_{g} \times p}$ which can be rendered via Gaussian Splatting \cite{kerbl20233d}. We choose to use 2DGS \cite{huang20242d} as our Gaussian splat parameterization, 
and predict Gaussian parameters from the final upsampled point cloud $(\mathbf{\hat{P}}_{3}, \mathbf{F}_{3})$ via MLPs. 
We supervise our Gaussian Prediction Head by rendering RGB images $\hat{I}$, depth maps $\hat{D}$, and normal maps $\hat{N}$ and computing rendering losses against the ground truth RGB images $I$, depth maps $D$, and normal maps $N$. Our final loss for VAE training is defined as:
{\small
\begin{align}
    \mathcal{L}_{render} = & \mathcal{L}_{recon} +
    \mathcal{L}_{rgb}(\hat{I}, I) + \lambda_{per}\mathcal{L}_{per}(\hat{I}, I) + \lambda_{d}\mathcal{L}_{d}(\hat{D}, D) + \lambda_{n}\mathcal{L}_{n}(\hat{N}, N) + \lambda_{KL}\mathcal{L}_{KL}
\end{align}
}
where $\mathcal{L}_{recon}$ is defined in \cref{eq:cd_recon}, $\mathcal{L}_{rgb}$ is the MSE loss, $\mathcal{L}_{per}$ is the LPIPS loss, $\mathcal{L}_{d}$ is an L1 depth loss, $\mathcal{L}_{n}$ is a cosine similarity loss on the normal vectors, and $\mathcal{L}_{KL}$ is the KL regularization on our latent space. For our experiments, we set $\lambda_{per}=10^{-1}$, $\lambda_{d}=10^{-1}$, $\lambda_{n}=10^{-1}$, and $\lambda_{KL} = 10^{-3}$.

\subsection{Generative point completion}
%
To produce scene completions, we introduce a two-stage flow model that learns to generate samples from our VAE's point cloud latent space when conditioned on sparse RGB-D views (Fig.~\ref{fig:gen_chunk_completion_arch}). This includes the point flow model (step 2 in Fig.~\ref{fig:gen_chunk_completion_arch}) which generates the sparse complete geometry from the output of the encoder, as well as the structured latent flow model (step 3 in Fig.~\ref{fig:gen_chunk_completion_arch}) which generates the appearance features on the sparse complete geometry. Both of them share the same conditioning features from both an RGB backbone and the point cloud encoder, as well as the structure of a local-global flow transformer. Hence, we describe these first before discussing the two flow models.   

\noindent \textbf{Conditioning for the flow models}
Unlike previous 3D generation works \cite{zhang2024clay, lan2024ga, xiang2025structured} that condition on tokens without explicit 3D coordinates, a main novelty in our approach is to condition our flow models on point cloud latents. Specifically, we use our point cloud encoder trained in Sec.~\ref{sec:encoder} which produces latents that have enough information for point cloud reconstruction and have explicit 3D locations for each latent. Conditioning on point cloud latents allows us to introduce 3D local attention as part of our flow transformer, which we found to be beneficial for modeling the local 3D geometry of the missing regions as well. Hence, we lift our sparse RGB-D input views to 3D and encode the partial input point cloud through the frozen VAE encoder $\mathcal{E}$ to produce a sparse featurized point cloud with points $\mathbf{P}_{partial}$ and features $\mathbf{F}_{partial}$. 

To capture appearance and semantic features that come from large-scale 2D pre-training, %
we extract feature maps from our RGB images using DINOv2 \cite{oquab2023dinov2} and lift them to 3D to produce a second point cloud with points $\mathbf{P}_{dino}$ and features $\mathbf{F}_{dino}$. After DINOv2 downsampling this is around the same resolution as the point cloud encoder after point cloud downsampling. The features from a 2D foundation model allow for better appearance reconstruction since the 2D backbone has seen a significantly larger amount of appearances in its training data than the 3D backbone.

\begin{figure*}[!t]
\centering
\includegraphics[width=0.99\linewidth]{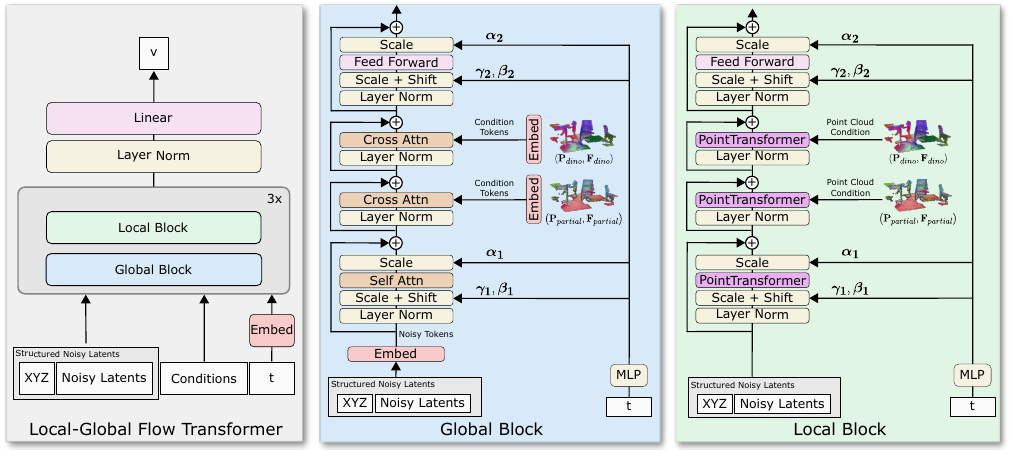}
\vskip -0.03in
\caption{Overview of our Local-Global Flow Transformer, where Global Blocks and Local Blocks are alternated to capture both the global context and local 3D geometry.}
\vskip -0.1in
\label{fig:flow_transformer_arch}
\end{figure*}

\noindent \textbf{Local-global flow transformer}
Conditional flow matching (CFM) \cite{lipman2022flow} learns a time-dependent velocity field $\mathbf{v_{\theta}}(\mathbf{x}_{t}, t)$ that follows a prescribed probability path between Gaussian noise $\mathbf{x}_{0} \sim \mathcal{N}(0, I)$ and data $\mathbf{x}_{1} \sim p_{data}$. The probability path is typically defined via linear interpolation $\mathbf{x}_{t} = (1 - t)\mathbf{x}_{0} + t\mathbf{x}_{1}$, and the velocity field $\mathbf{v_{\theta}}(\mathbf{x}_{t}, t)$ is learned by minimizing the CFM objective:
{\small
\begin{align}
    \label{eq:cfm}
    \mathcal{L}_{CFM} = \mathbb{E}_{t, \mathbf{x}_{0}, \mathbf{x}_{1}} \| \mathbf{v_{\theta}}(\mathbf{x}_{t}, t) - (\mathbf{x}_{1} - \mathbf{x}_{0})\|^{2}
\end{align} 
}
We use \cref{eq:cfm} for training our flow models and note that data samples $\mathbf{x}_{1}$ are defined per setting. For our point flow model, $\mathbf{x}_{1}$ is a point $\mathbf{p} \in \mathbb{R}^{3}$ from a complete point cloud $\mathbf{P}_{clean}$, while for our latent flow model, $\mathbf{x}_{1}$ is a latent feature $\mathbf{f} \in \mathbb{R}^{d}$ from a VAE point cloud latent $\mathbf{F}_{clean}$. At inference time, we generate samples 
by solving the ODE $\frac{d}{dt}\mathbf{x}_{t} = \mathbf{v_{\theta}}(\mathbf{x}_{t}, t)$ from $t=0 \rightarrow 1$ using the Euler method.

We model our velocity field $\mathbf{v}_{\theta}$ as a transformer. Our architecture shares similarities with DiT \cite{peebles2023scalable}. However, we observe that, on scene level data, global attention alone is only able to capture the coarse structure of objects but lacks smooth local geometry. To address this, we propose an alternating 3D global and local attention scheme in our flow transformer instead of the typical full global attention. Local attention allows our noisy points to refine its structure by querying local neighborhoods of the partially observed geometry, which we find helps our model recover sharper geometric details (see Fig.~\ref{fig:flow_ablation} for qualitative comparisons). 
We present an overview of our flow transformer in Fig.~\ref{fig:flow_transformer_arch}.

Our Local-Global Flow Transformer takes the following as input: a timestep $t$, encoded partial observations $\mathcal{C} = \{ (\mathbf{P}_{partial}, \mathbf{F}_{partial}), (\mathbf{P}_{dino}, \mathbf{F}_{dino})\}$, and a set of structured noisy latents consisting of XYZ point coordinates and per-point noisy latents. 
Noisy latents are processed through a series of $3$ alternating global and local attention blocks before being passed through a final linear layer to predict velocity. 
Within each block, self-attention is first performed, followed by cross-attention layers with the partial point cloud from the point cloud encoder, and then cross-attention with the partial point cloud from the RGB encoder. 
In our local blocks, we compute attention over local point neighborhoods using PointTransformer \cite{zhao2021point}, which utilizes relative position encodings to learn detailed point geometry. Time embeddings are integrated through Adaptive Layer Norm as in \cite{peebles2023scalable}. 

\noindent \textbf{Point flow}
\label{sec:pointflow}
Given the partially observed scene, our point flow model generates a sparse point cloud representing a coarse version of complete scene geometry. Our flow model operates directly in the point cloud space and we parameterize the velocity field with our local–global flow transformer. Since standard flow matching can induce large transport costs and higher sampling trajectory curvatures for point clouds \cite{hui2025not}, we follow previous works \cite{song2023equivariant, klein2023equivariant, vogel2024p2p, hui2025not} and adopt Optimal Transport (OT) flows between Gaussian noise $\mathbf{P}_{noise}$ and complete target point cloud $\mathbf{P}_{clean}$.


Our complete target point clouds $\mathbf{P}_{clean}$ used for training are obtained through furthest point sampling from dense point clouds. This typically biases sampling towards the background, with more points being on walls and floors instead of the foreground objects (e.g., chairs). To counteract this, we introduce a weighting on the CFM objective in \cref{eq:cfm} that boosts foreground object reconstruction. In particular, for each point $\mathbf{p}_{1}^{i} \in \mathbf{P}_{clean}$, we assign a weight $w^{i} = w_{fg}^{i} \cdot w_{density}^{i}$ where:
{\small
\begin{align}
    w_{fg}^{i} & = \begin{cases}
                             \max(1, (N_{bg} / N_{fg})^{\alpha}) & \text{if $\mathbf{p}_{1}^{i}$ in foreground} \\
                             1 & \text{otherwise}
                           \end{cases} \\
    w_{density}^{i} & = \left( \frac{1}{| N(\mathbf{p}_{1}^{i})|}\sum_{j \in N(\mathbf{p}_{1}^{i})}{\| \mathbf{p}_{1}^{i} - \mathbf{p}_{1}^{j}\|_{2}} \right)^{beta}
\end{align}
}
where $N_{bg}$ and $N_{fg}$ are the number of background and foreground points in $\mathbf{P}_{clean}$, $N(\mathbf{p}_{1}^{i})$ corresponds to the indices of the K-nearest neighbors around point $\mathbf{p}_{1}^{i}$, and $\alpha$ and $\beta$ are scalars. Intuitively, $w_{fg}^{i}$ boosts the importance of foreground points in $\mathbf{P}_{clean}$, while $w_{density}^{i}$ prioritizes low density regions, which typically correspond to thin structures (e.g., legs of chairs) in sparse point clouds.

\noindent \textbf{Structured latent flow}
\label{sec:latentflow}
Our latent flow model generates per-point appearance features for the complete geometry predicted by the point flow model via the local-global flow transformer. During training, we obtain clean latents $\mathbf{F}_{clean} \in \mathbb{R}^{N_{sparse} \times d}$ by passing a complete point cloud through our frozen VAE encoder to produce structured latents $(\mathbf{P}_{clean}, \mathbf{F}_{clean})$. Unlike the point flow model, here we use standard flow matching instead of OT Flows. Noisy latents at timestep $t$ are created by interpolating between $\mathbf{F}_{clean}$ and Gaussian noise $\mathbf{F}_{noise} \in \mathbb{R}^{N_{sparse} \times d}$. During training, noisy latents are assigned to each point from the ground-truth sparse complete geometry $\mathbf{P}_{clean}$ as input to the local-global flow transformer. At inference, full Gaussian noise $\mathbf{F}_{noise}$ is attached to the predicted sparse complete geometry $\mathbf{\hat{P}}_{clean}$ to be used as input for denoising. After the clean appearance latents are generated, the pre-trained decoder (Sec.~\ref{sec:decoder}) can decode them into Gaussian Splat parameters and render them from any viewpoint.

\vspace{-0.03in}
\section{Experiments}
\vspace{-0.03in}
\label{sec:experiments}

\noindent \textbf{Implementation details}
For training our Gaussian Splat VAE, we use a batch size of 2 and a learning rate of $1e-4$ which is linearly decayed by a rate of $0.75$ every $50$ epochs. We train for 400 epochs on a single NVIDIA H100, which takes approximately 36 hours. For training our flow models, we use a batch size of $15$ and a learning rate of $1e-4$. 
We train each flow model on $3$ NVIDIA L40S, with the point flow model being trained for 2000 epochs and the latent flow model being trained for 1500 epochs, taking approximately 4 and 3 days, respectively. At inference, we use 60 sampling steps for generating geometry and appearance with our flow models. We refer readers to our appendix for more model architecture and training details.


\noindent \textbf{Datasets}
We jointly train our model on a mix of real data from ScanNet++ \cite{yeshwanth2023scannet++} and synthetic data from the 3D-FRONT dataset \cite{fu20213dfuture, fu20213dfront}, where we use the official ScanNet++ train split consisting of 856 scenes and randomly select another 595 rooms from 3D-FRONT. For evaluation, we select 15 scenes from the ScanNet++ validation set and 10 unseen rooms from 3D-FRONT. We further perform evaluation on an additional 4 scenes from the Replica dataset \cite{straub2019replica} to evaluate our method's generalization capabilities. For each evaluation scene, we select $3$ to $4$ input views, which when lifted to 3D produce a point cloud with sufficiently missing geometry compared to the ground truth meshes. We further select $3$ to $4$ test views per scene, ensuring that a portion of each view's image corresponds to a region of missing geometry. In this way, we can evaluate our methods ability to do both interpolation and extrapolation.


\begin{table}[!b]
\centering
\scriptsize
\caption{Quantitative results on the 3D-FRONT dataset.
Methods below the separator use 3D-FRONT training data;
$\dagger$ denotes fine-tuned baselines.}
\label{tab:threedfront}
\begin{tabular}{l c c c c @{\hspace{1.5em}} c c c @{\hspace{1.5em}} c}
\toprule
& \multicolumn{4}{c@{\hspace{1.5em}}}{Geometry}
& \multicolumn{3}{c@{\hspace{1.5em}}}{Appearance}
& Consistency \\
\cmidrule(r{1.5em}){2-5}
\cmidrule(r{1.5em}){6-8}
\cmidrule(r){9-9}
& CD $\downarrow$ & P-OCD $\downarrow$
& M-OCD $\downarrow$ & L1 $\downarrow$
& PSNR $\uparrow$ & SSIM $\uparrow$
& LPIPS $\downarrow$ & MEt3R $\downarrow$ \\
\midrule
GenRC \cite{li2024genrc}
& 0.1149 & 0.0166 & 0.1198 & 0.3735
& 16.53 & 0.7073 & 0.4469 & 0.5522 \\
ViewCrafter \cite{yu2025viewcrafter}
& * & * & * & *
& 17.51 & 0.7447 & 0.3509 & 0.7087 \\
GenFusion \cite{wu2025genfusion}
& 0.0612 & \textbf{0.0003} & 0.0837 & 0.3283
& 15.82 & 0.7342 & 0.4832 & 0.7204 \\
G4Splat \cite{ni2026g4splat}
& 0.0739 & 0.0183 & 0.0599 & 0.3186
& 16.10 & 0.7231 & 0.4384 & 0.5880 \\
\midrule
GenRC$^\dagger$ \cite{li2024genrc}
& 0.1132 & 0.0210 & 0.1156 & 0.3778
& 17.22 & 0.7452 & 0.4181 & 0.5663 \\
ViewCrafter$^\dagger$ \cite{yu2025viewcrafter}
& * & * & * & *
& 18.16 & \textbf{0.7694} & \textbf{0.3429} & 0.6435 \\
InvisiSplat (Ours)
& \textbf{0.0408} & \textbf{0.0003}
& \textbf{0.0338} & \textbf{0.0931}
& \textbf{19.05} & 0.7505 & 0.3581 & \textbf{0.5007} \\
\bottomrule
\end{tabular}
\end{table}

\noindent \textbf{Metrics}
We evaluate our approach in terms of geometry, appearance, and multi-view consistency. For geometry, we compute Chamfer distance (CD) between predicted and ground-truth point clouds. Partial reconstruction quality (P-OCD) is measured using one-sided CD from the partial input to the prediction. To isolate completion evaluation to areas missing from the partial input, we extract missing regions from the ground-truth point cloud and compute its one-sided CD to the prediction (M-OCD). We also report L1 error on rendered depth maps. For appearance, we use PSNR, SSIM, and LPIPS. For multi-view consistency, we apply MEt3R \cite{asim2025met3r} to rendered views, measuring similarity in overlapping regions to assess consistency across viewpoints.

\noindent \textbf{Baselines} We compare our approach against several sparse view scene completion methods. GenRC \cite{li2024genrc} iteratively builds a complete textured mesh by leveraging StableDiffusion \cite{rombach2022high} for image and panorama inpainting. ViewCrafter \cite{yu2025viewcrafter} uses an inpainting video diffusion model for novel view synthesis trained on a large scale video dataset from DL3DV \cite{ling2024dl3dv} and RealEstate10k \cite{zhou2018stereo}. GenFusion \cite{wu2025genfusion} and G4Splat \cite{ni2026g4splat} propose iterative reconstruction and repairing algorithms using 2DGS \cite{huang20242d} and a video diffusion model trained on large scale video datasets \cite{ling2024dl3dv, ma2025you}.

\begin{table}[!t]
\caption{Quantitative results on the ScanNet++ dataset.}
\label{tab:scannetplusplus}
\scriptsize

\begin{center}
    \begin{tabular}{l c c c c @{\hspace{1.5em}} c c c @{\hspace{1.5em}} c}
    \toprule
    & \multicolumn{4}{c@{\hspace{1.5em}}}{Geometry} & \multicolumn{3}{c@{\hspace{1.5em}}}{Appearance} & Consistency \\
    \cmidrule(r{1.5em}){2-5} \cmidrule(r{1.5em}){6-8}  \cmidrule(r){9-9}
    & CD $\downarrow$ & P-OCD $\downarrow$ & M-OCD $\downarrow$ & L1 $\downarrow$ & PSNR $\uparrow$ & SSIM $\uparrow$ & LPIPS $\downarrow$ & MEt3R $\downarrow$ \\
    \midrule
    GenRC \cite{li2024genrc} & 0.0984 & 0.0114 & 0.1776 & 0.1348 & \textbf{17.24} & \textbf{0.7067} & 0.3820 & \textbf{0.4844} \\ 
    ViewCrafter \cite{yu2025viewcrafter} & * & * & * & * & 14.04 & 0.5954 & 0.5111 & 0.7805 \\ 
    GenFusion \cite{wu2025genfusion} & 0.0375 & \textbf{0.0002} & 0.0800 & 0.2089 & 15.63 & 0.6641 & 0.5027 & 0.6955 \\ 
    G4Splat \cite{ni2026g4splat} & 0.0432 & 0.0086 & 0.0491 & 0.0941 & 16.79 & 0.6894 & 0.4154 & 0.5377 \\ 
    InvisiSplat (Ours) & \textbf{0.0089} & \textbf{0.0002} & \textbf{0.0090} & \textbf{0.0544} & 16.82 & 0.6931 & \textbf{0.3696} & 0.4959 \\
    \bottomrule
    \end{tabular}
\end{center}
\end{table}

\begin{table}[!h]
\scriptsize
\centering
\caption{Quantitative results when generalizing to the Replica dataset.}
\begin{tabular}{l c c c c @{\hspace{1.5em}} c c c @{\hspace{1.5em}} c}
\toprule
& \multicolumn{4}{c@{\hspace{1.5em}}}{Geometry} & \multicolumn{3}{c@{\hspace{1.5em}}}{Appearance} & Consistency \\
\cmidrule(r{1.5em}){2-5} \cmidrule(r{1.5em}){6-8}  \cmidrule(r){9-9}
& CD $\downarrow$ & P-OCD $\downarrow$ & M-OCD $\downarrow$ & L1 $\downarrow$ & PSNR $\uparrow$ & SSIM $\uparrow$ & LPIPS $\downarrow$ & MEt3R $\downarrow$ \\
\midrule
GenRC \cite{li2024genrc} & 0.0582 & 0.0163 & 0.0653 & 0.1764 & 21.86 & 0.8127 & 0.3662 & \textbf{0.4757} \\ 
ViewCrafter \cite{yu2025viewcrafter} & * & * & * & * & 20.49 & 0.8021 & \textbf{0.3295} & 0.5637 \\ 
G4Splat \cite{ni2026g4splat} & 0.0115 & 0.0013 & 0.0226 & 0.0522 & \textbf{24.21} & 0.8386 & 0.3693 & 0.5216 \\ 
InvisiSplat (Ours) & \textbf{0.0030} & \textbf{0.0002} & \textbf{0.0015} & \textbf{0.0390} & 24.01 & \textbf{0.8442} & 0.3365 & 0.4777 \\
\bottomrule
\end{tabular}
\label{tab:replica}
\end{table}

\begin{figure}[!t]
\centering
\setlength{\tabcolsep}{2pt}
\renewcommand{\arraystretch}{0.8}  
\begin{tabular}{c c c c c c c}

& {\scriptsize Partial Scan} & {\scriptsize GenRC} & {\scriptsize GenFusion} & {\scriptsize G4Splat} & {\scriptsize InvisiSplat (Ours)} & {\scriptsize GT} \\

\multirow{2}{*}[0.6em]
{
  \rotatebox{90}{\tiny 3D-FRONT}
}
& \includegraphics[width=0.135\linewidth]{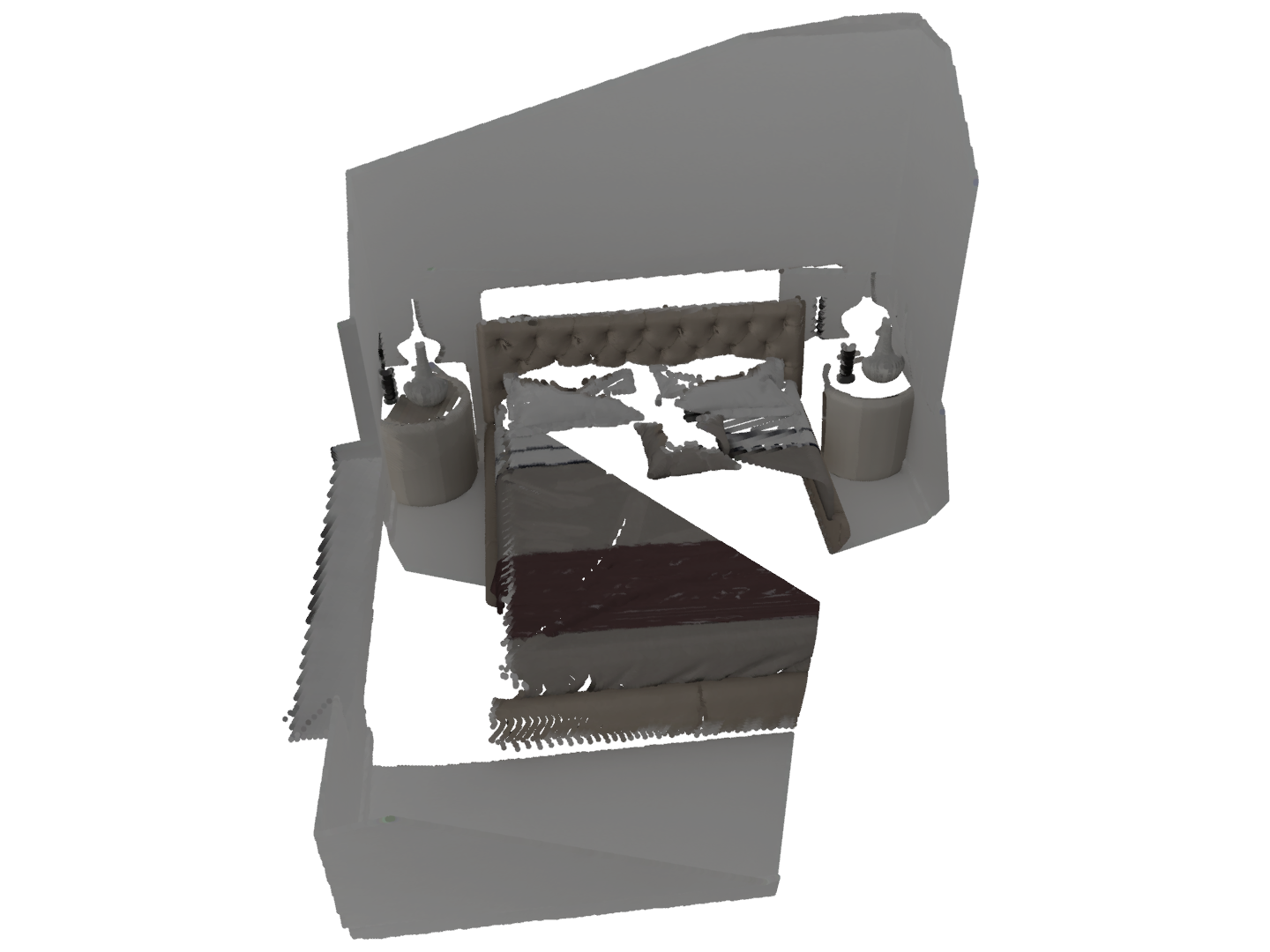}
& \includegraphics[width=0.135\linewidth]{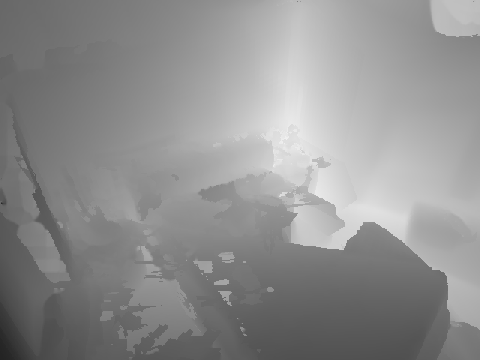}
& \includegraphics[width=0.135\linewidth]{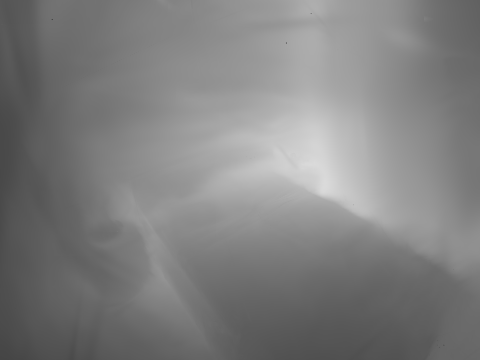}
& \includegraphics[width=0.135\linewidth]{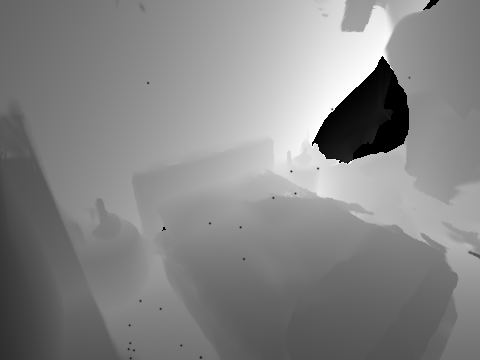}
& \includegraphics[width=0.135\linewidth]{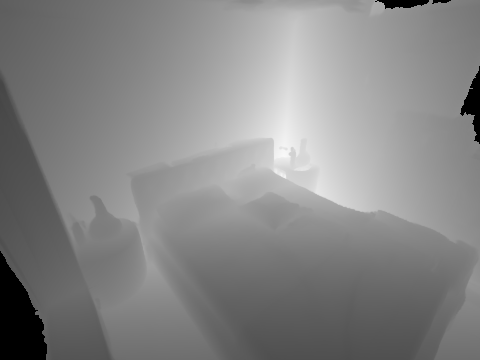}
& \includegraphics[width=0.135\linewidth]{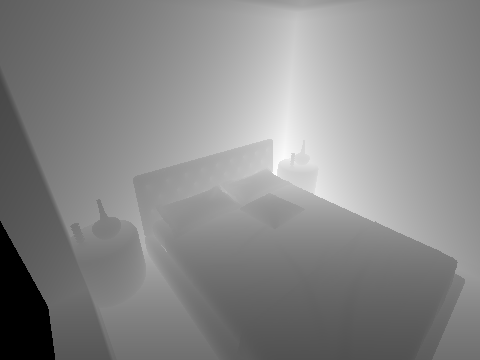}
\\

& \includegraphics[width=0.135\linewidth]{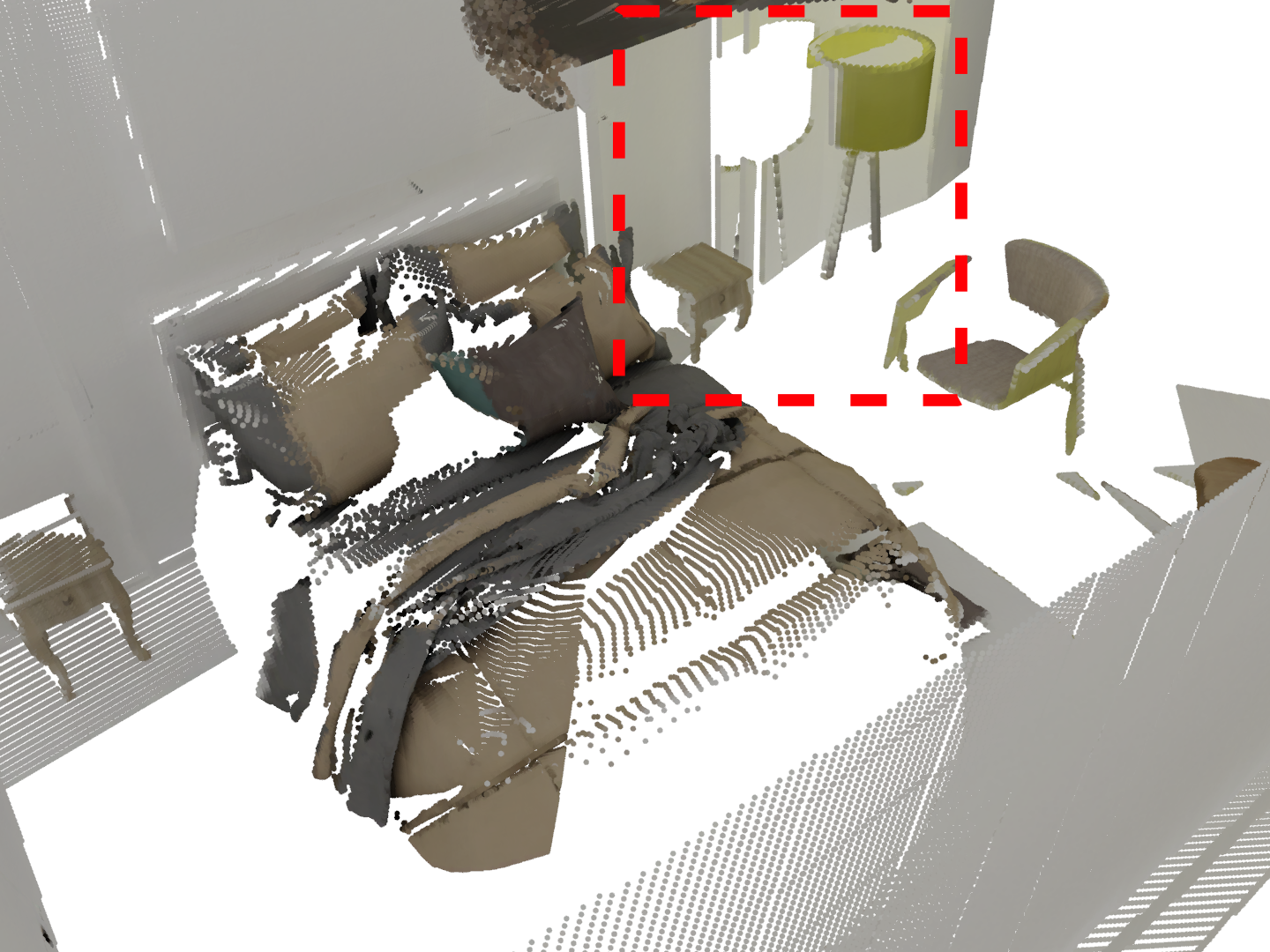}
& \includegraphics[width=0.135\linewidth]{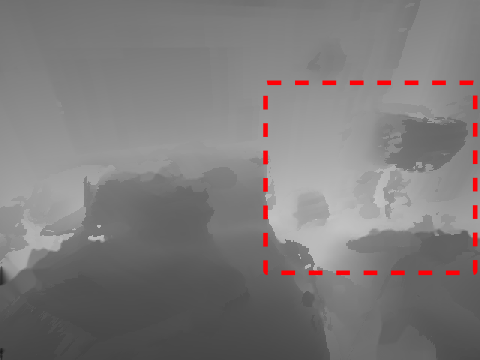}
& \includegraphics[width=0.135\linewidth]{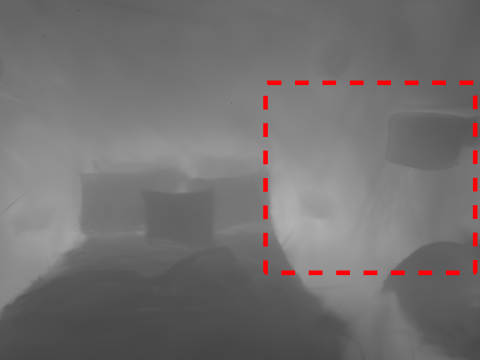}
& \includegraphics[width=0.135\linewidth]{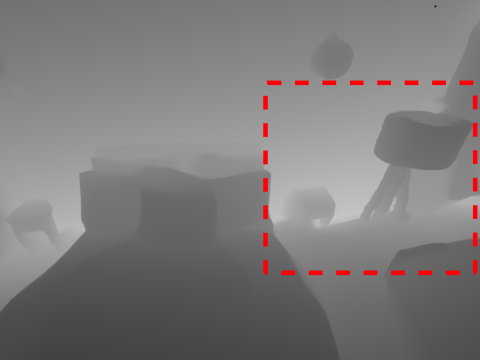}
& \includegraphics[width=0.135\linewidth]{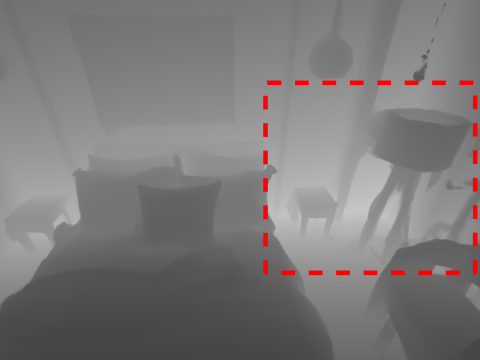}
& \includegraphics[width=0.135\linewidth]{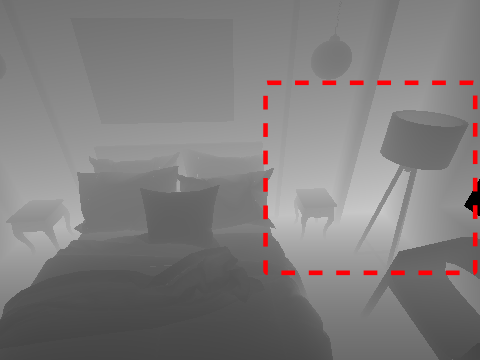}
\\

\multirow{2}{*}[0.8em]
{
  \rotatebox{90}{\scriptsize ScanNet++}
}
& \includegraphics[width=0.135\linewidth]{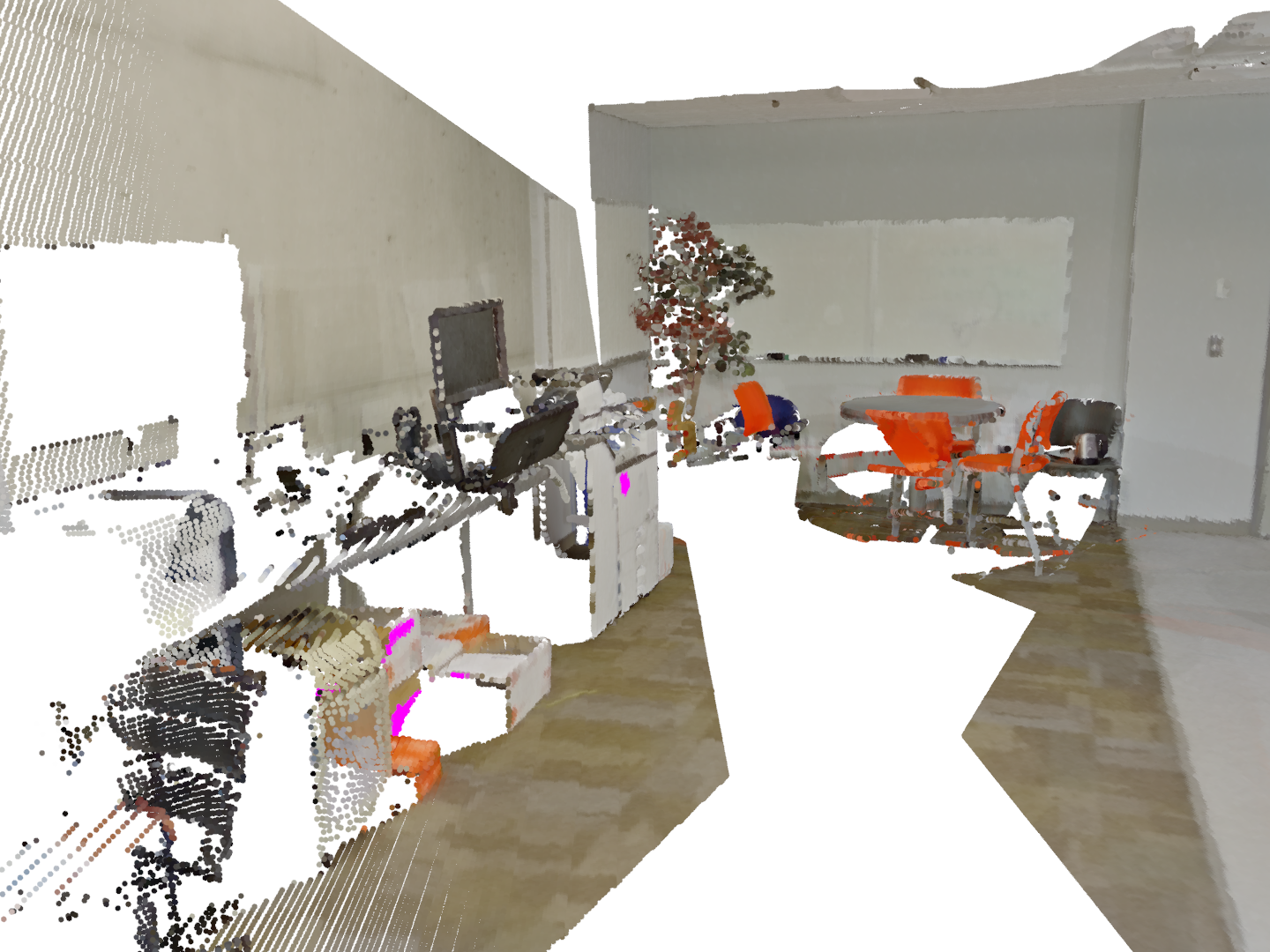}
& \includegraphics[width=0.135\linewidth]{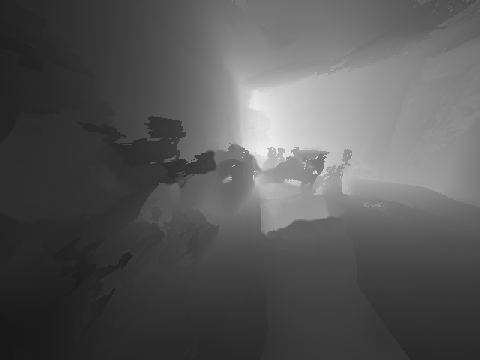}
& \includegraphics[width=0.135\linewidth]{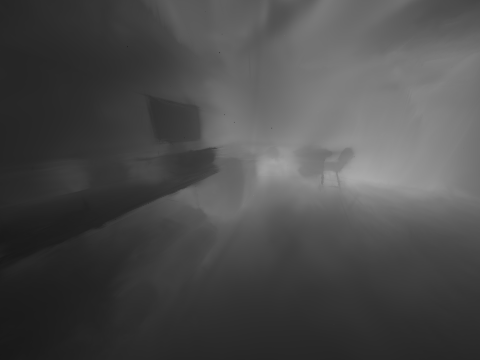}
& \includegraphics[width=0.135\linewidth]{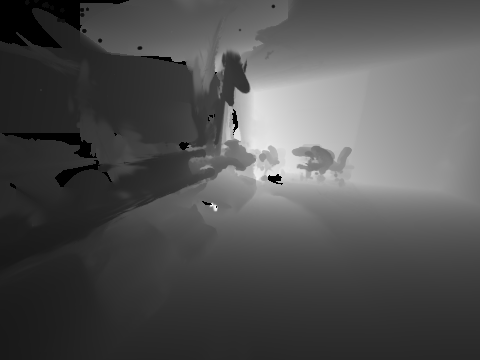}
& \includegraphics[width=0.135\linewidth]{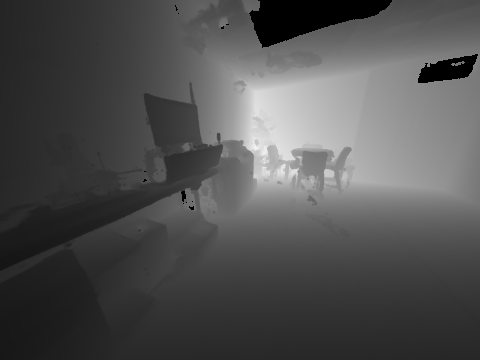}
& \includegraphics[width=0.135\linewidth]{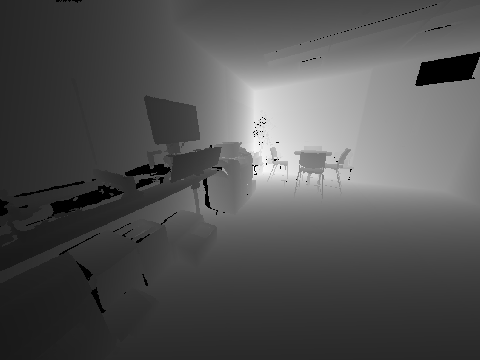}
\\

& \includegraphics[width=0.135\linewidth]{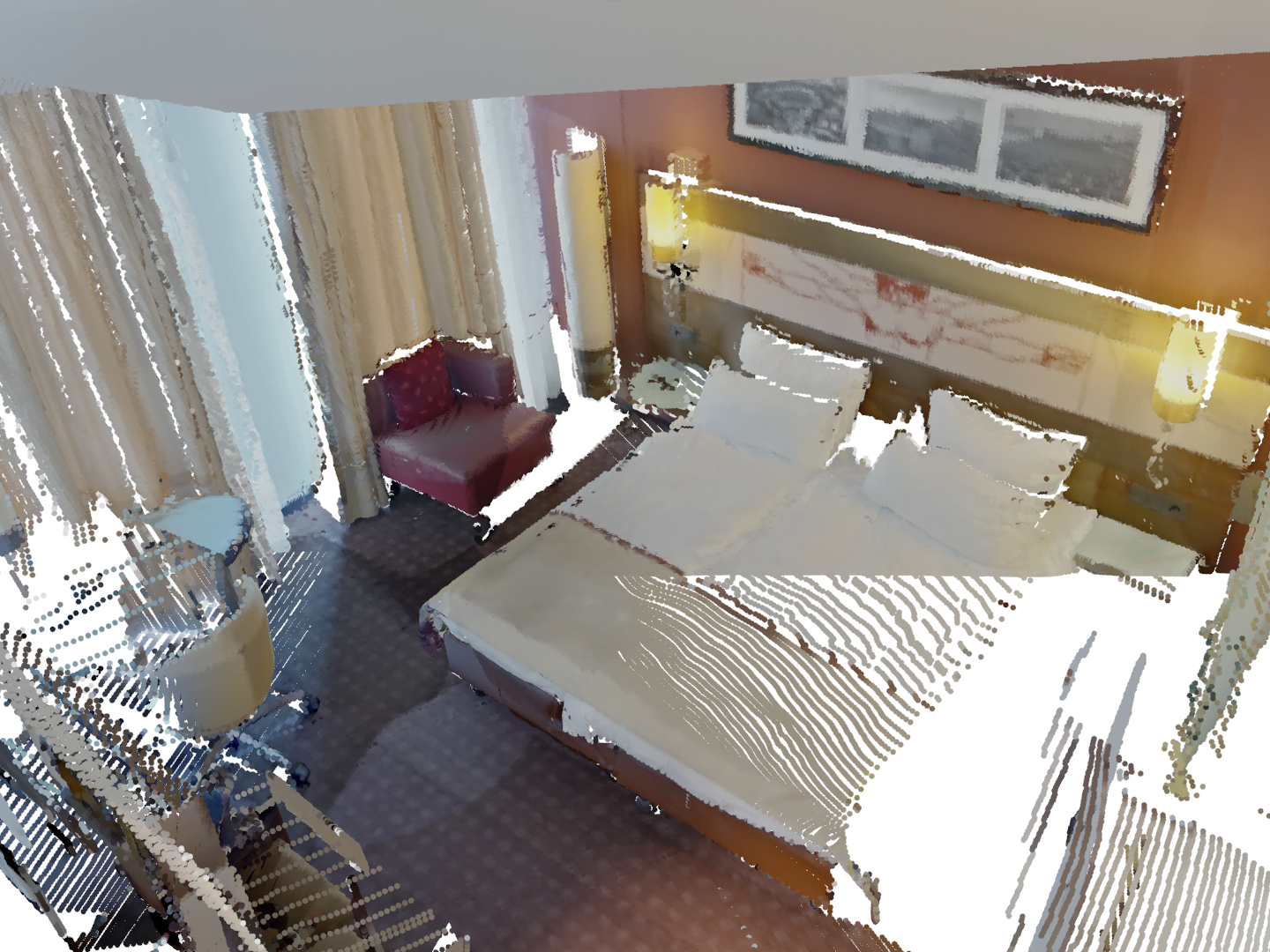}
& \includegraphics[width=0.135\linewidth]{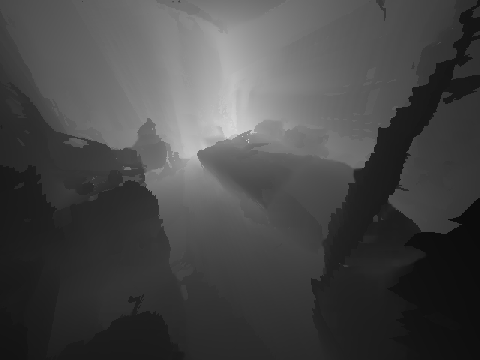}
& \includegraphics[width=0.135\linewidth]{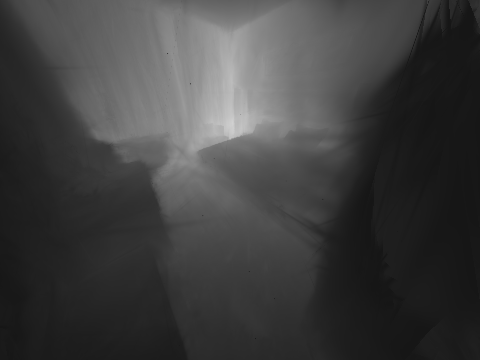}
& \includegraphics[width=0.135\linewidth]{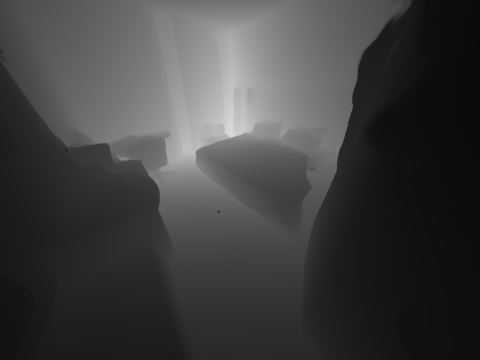}
& \includegraphics[width=0.135\linewidth]{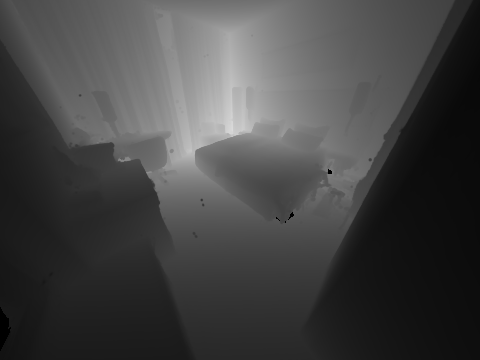}
& \includegraphics[width=0.135\linewidth]{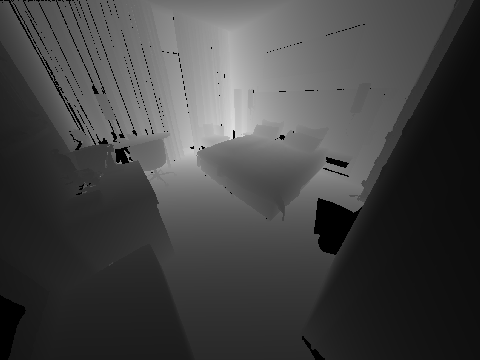}

\end{tabular}
\vspace{-0.03in}
\caption{Qualitative comparison of geometry completion.} 
\label{fig:rendered_depth}
\vspace{-0.15in}
\end{figure}

\vspace{-0.03in}
\subsection{Results}
\noindent \textbf{Geometry quality}
We quantitatively evaluate 3D reconstruction and completion on the 3D-FRONT dataset in Table~\ref{tab:threedfront}. GenRC performs poorly in both partial reconstruction (P-OCD) and completion (M-OCD), and further finetuning of the method on 3D-FRONT does not improve geometry quality. GenFusion achieves strong partial reconstruction but struggles to complete missing geometry, reflected by its high M-OCD. Conversely, G4Splat attains stronger completion but weaker partial reconstruction, with lower M-OCD yet high P-OCD. In contrast, our method performs strongly across all metrics, improving completion (M-OCD) \textbf{by 44\%} and overall reconstruction (CD) \textbf{by 33\%} over the best baseline. It is also the only method to produce accurate, complete rendered depth maps, reducing L1 depth error \textbf{by 70\%}.
Qualitative results in Fig.~\ref{fig:rendered_depth} show that GenRC and G4Splat suffer from large holes and artifacts. GenFusion yields complete but heavily blurred results, likely because Gaussians are stretched to fill missing regions rather than placed on missing surfaces, which would coincide with its high M-OCD. In contrast, our method produces sharp, complete depth maps even for fine-grained objects (e.g., the standing lamp and bedside table in row 2 of Fig.~\ref{fig:rendered_depth}). Similar trends hold on real scenes in ScanNet++ (Table~\ref{tab:scannetplusplus}), where we achieve \textbf{76\%, 82\%, and 42\%} relative improvements in CD, M-OCD, and L1 depth error over the best baseline, respectively. 
Furthermore, our method also demonstrates strong generalization to Replica (Table~\ref{tab:replica}), reducing completion error (M-OCD) \textbf{by 93\%}, alongside reductions of \textbf{74\%} in CD and \textbf{25\%} in L1 depth error over the best baseline.

\noindent \textbf{Appearance quality}
We present qualitative results of appearance completion in Fig.~\ref{fig:rendered_images}. GenRC's renderings suffer from artifacts due to poor mesh geometry. Those artifacts albeit are usually in small regions, hence do not affect per-pixel metrics such as PSNR and SSIM as much, yet its perceptual metric LPIPS suffers a bit. ViewCrafter produces sharp images but their renderings are not guaranteed to be consistent with the input (e.g., pillows on the bed in row 1 and the originally oval dining table in row 2). GenFusion and G4Splat yield blurred or incomplete results in regions that are not well observed, as their initial 3DGS reconstructions are poor and multi-view inconsistencies from their video diffusion inpainting exacerbate errors. In contrast, our method demonstrates reasonable sharpness in the renderings and produces plausible appearance completion while respecting what has been partially observed. 
Quantitatively, our method achieves the best PSNR on 3D-FRONT (Table~\ref{tab:threedfront}), the best LPIPS on ScanNet++ (Table~\ref{tab:scannetplusplus}), and the best SSIM when generalizing to Replica (Table~\ref{tab:replica}), while ranking second on the remaining appearance metrics for each dataset.

\begingroup
\begin{figure}[!t]
\begin{center}
\setlength{\tabcolsep}{2pt}
\renewcommand{\arraystretch}{0.8}  
\begin{tabular*}{\linewidth}{@{}c c c c c c c c@{}}
& {\scriptsize Partial Scan} & {\scriptsize GenRC} & {\scriptsize  ViewCrafter} & {\scriptsize GenFusion} & {\scriptsize G4Splat} & {\scriptsize InvisiSplat (Ours)} & {\scriptsize GT} \\

\multirow{2}{*}[1.05em]
{
  \rotatebox{90}{\scriptsize 3D-FRONT}
}
& \includegraphics[width=0.128\linewidth]{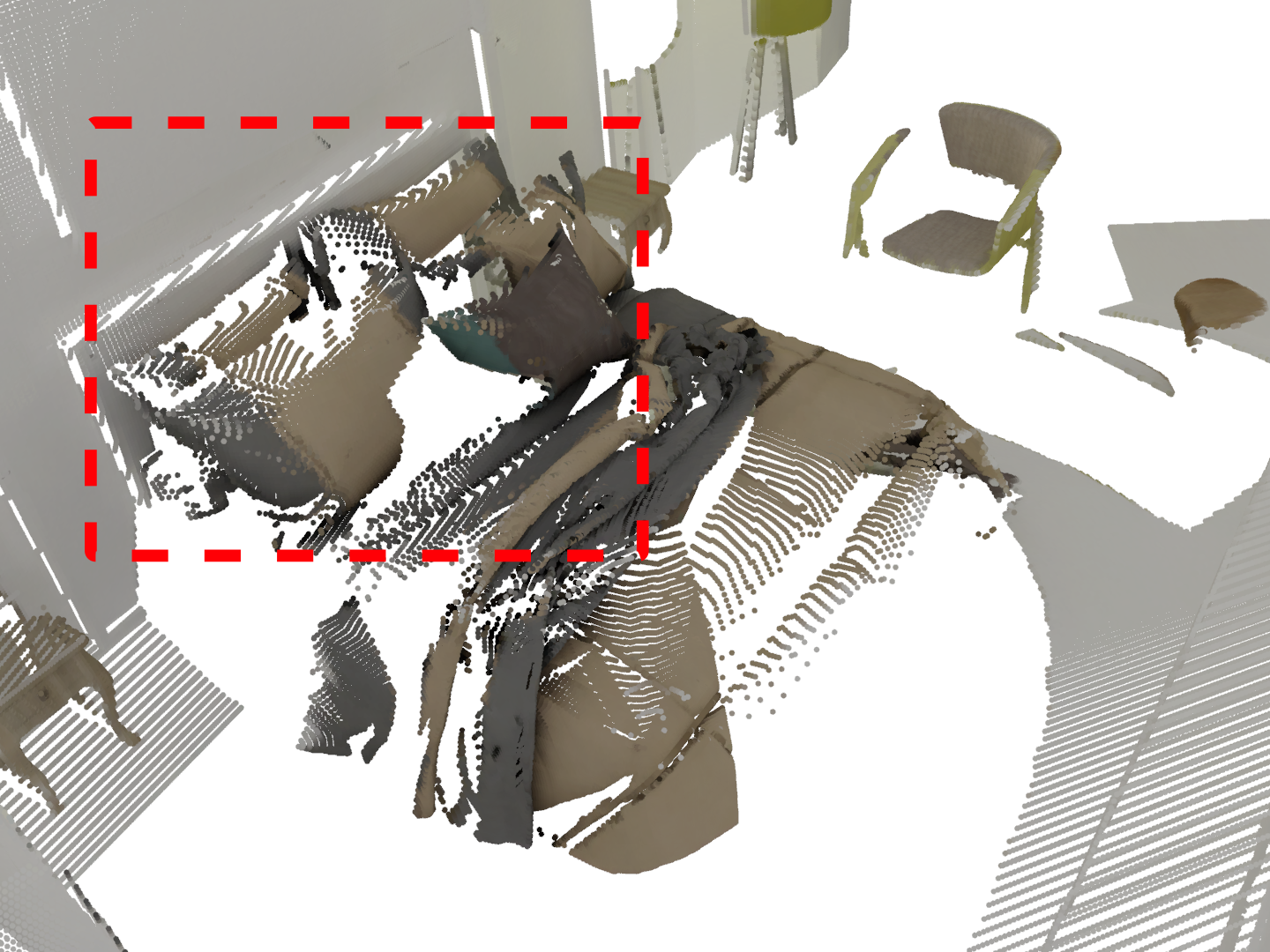}
& \includegraphics[width=0.128\linewidth]{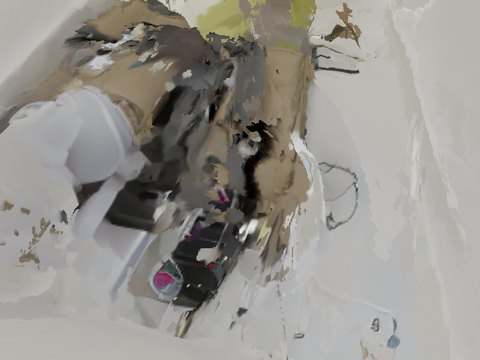}
& \includegraphics[width=0.128\linewidth]{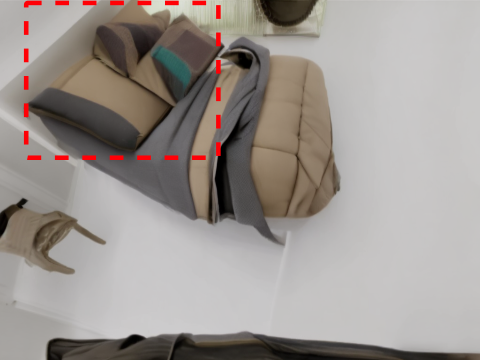}
& \includegraphics[width=0.128\linewidth]{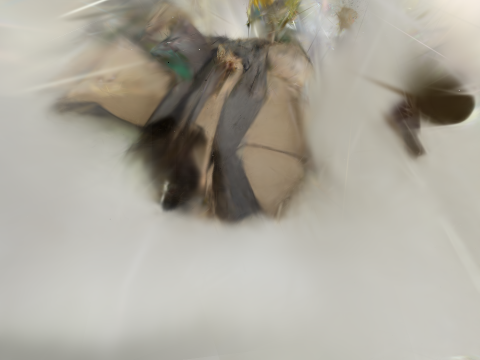}
& \includegraphics[width=0.128\linewidth]{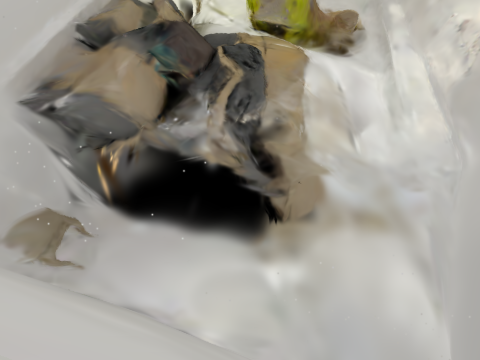}
& \includegraphics[width=0.128\linewidth]{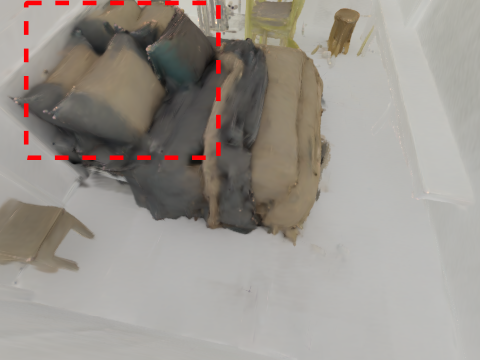}
& \includegraphics[width=0.128\linewidth]{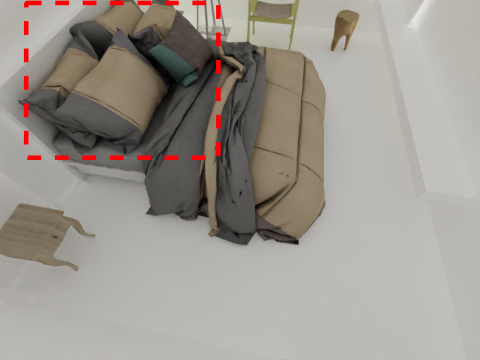}
\\

& \includegraphics[width=0.128\linewidth]{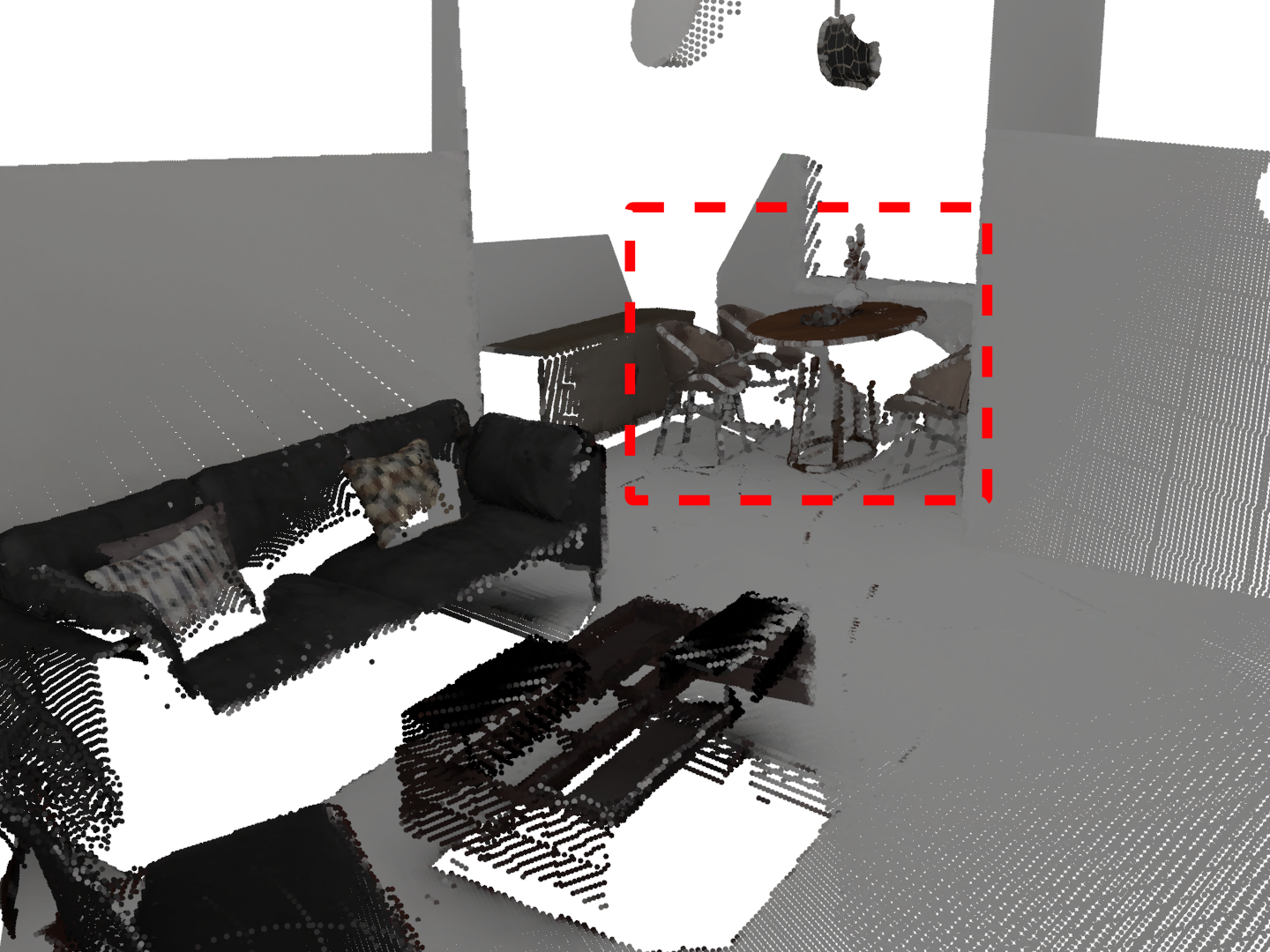}
& \includegraphics[width=0.128\linewidth]{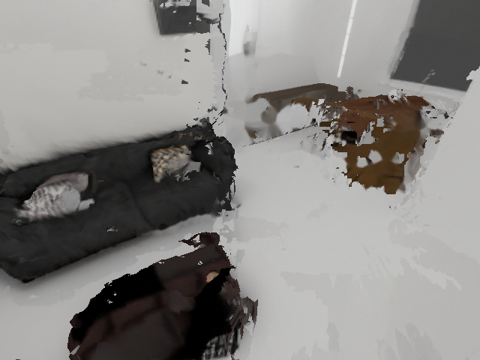}
& \includegraphics[width=0.128\linewidth]{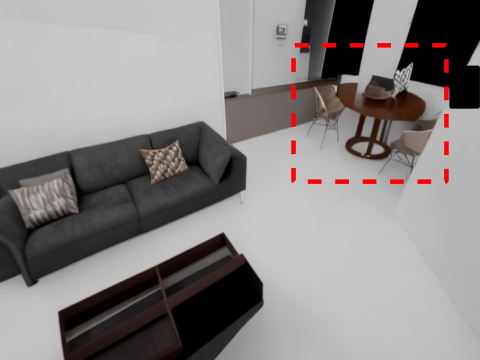}
& \includegraphics[width=0.128\linewidth]{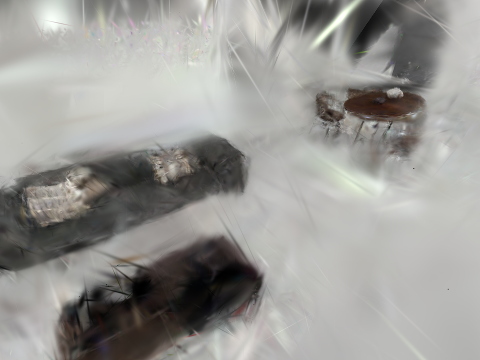}
& \includegraphics[width=0.128\linewidth]{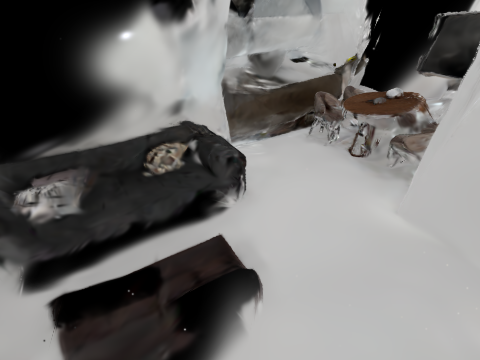}
& \includegraphics[width=0.128\linewidth]{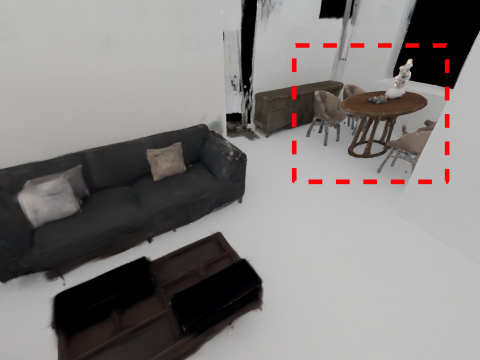}
& \includegraphics[width=0.128\linewidth]{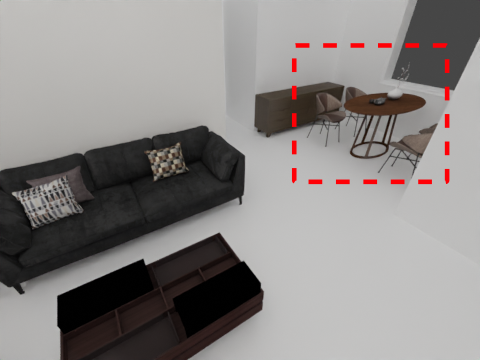}
\\

\multirow{2}{*}[1.05em]
{
  \rotatebox{90}{\scriptsize ScanNet++}
}
& \includegraphics[width=0.128\linewidth]{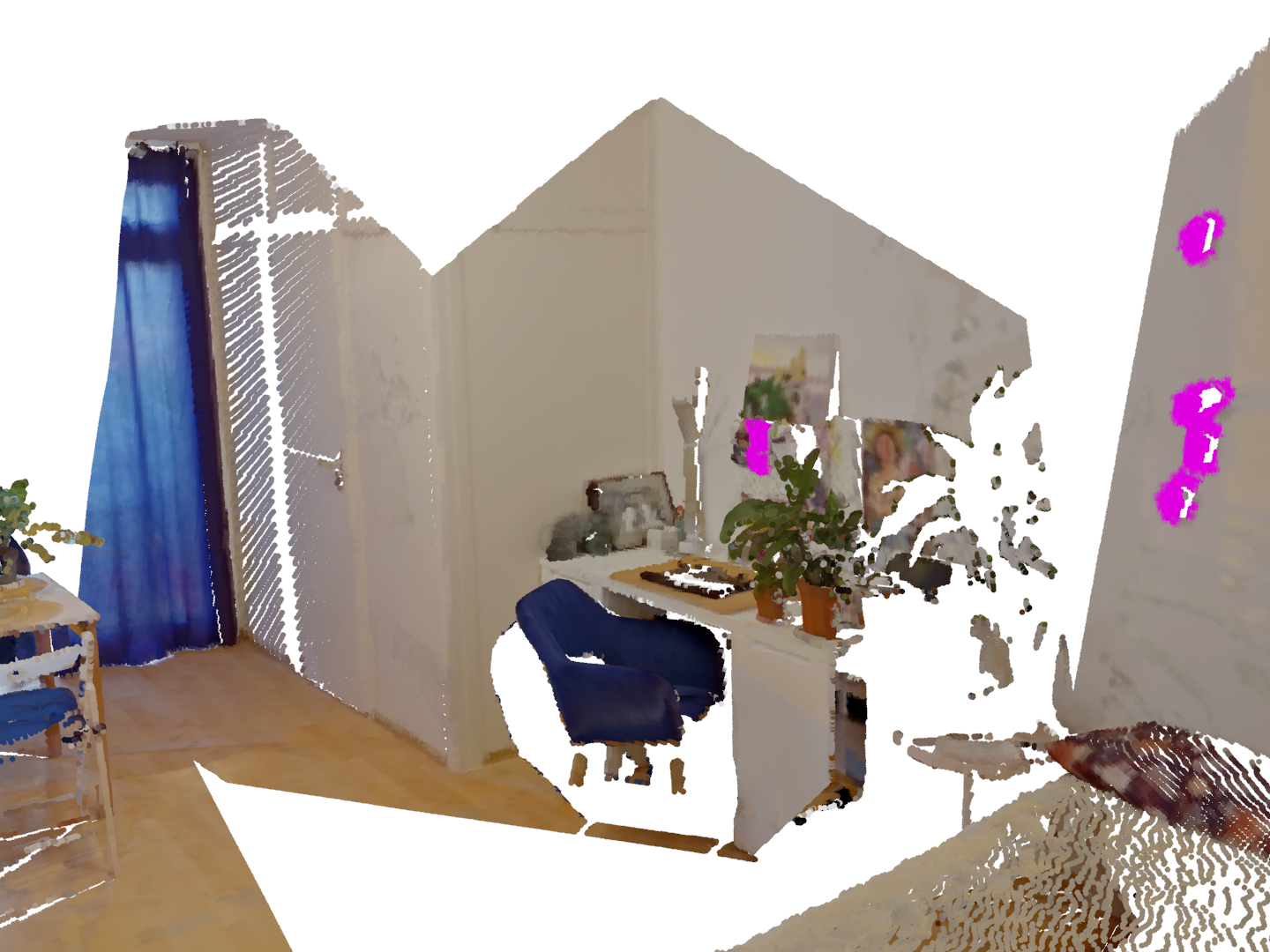}
& \includegraphics[width=0.128\linewidth]{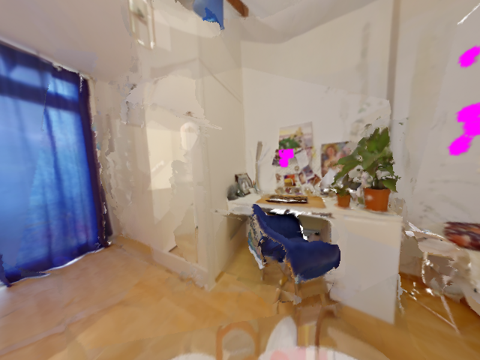}
& \includegraphics[width=0.128\linewidth]{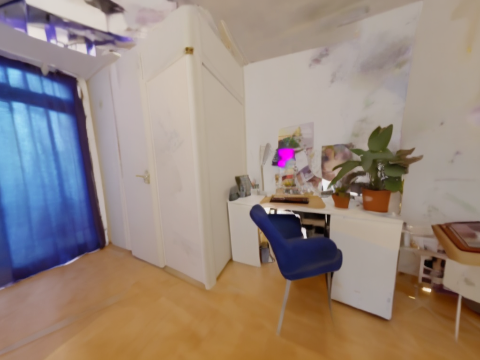}
& \includegraphics[width=0.128\linewidth]{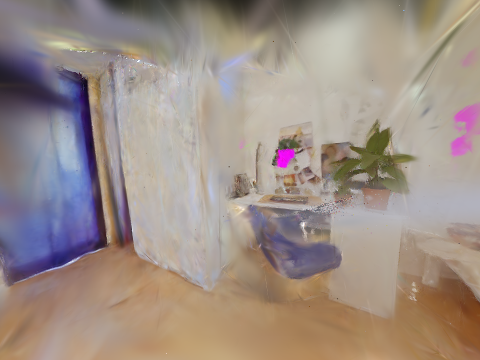}
& \includegraphics[width=0.128\linewidth]{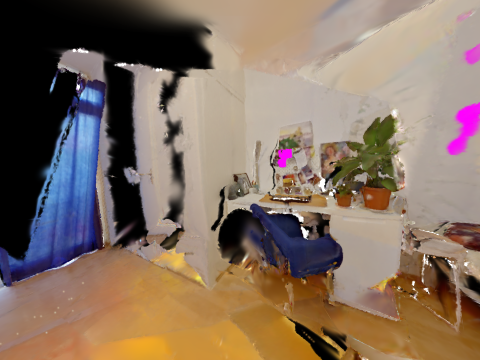}
& \includegraphics[width=0.128\linewidth]{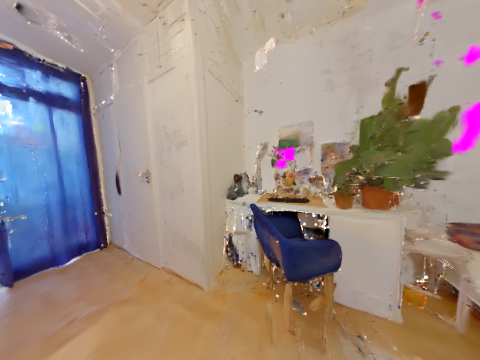}
& \includegraphics[width=0.128\linewidth]{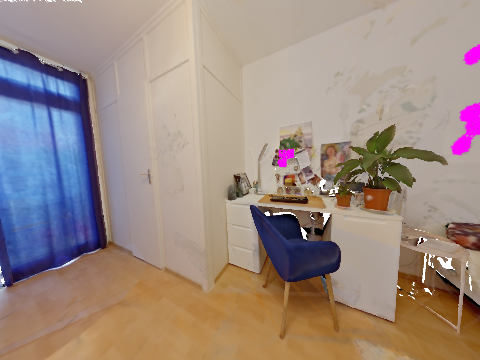}
\\

& \includegraphics[width=0.128\linewidth]{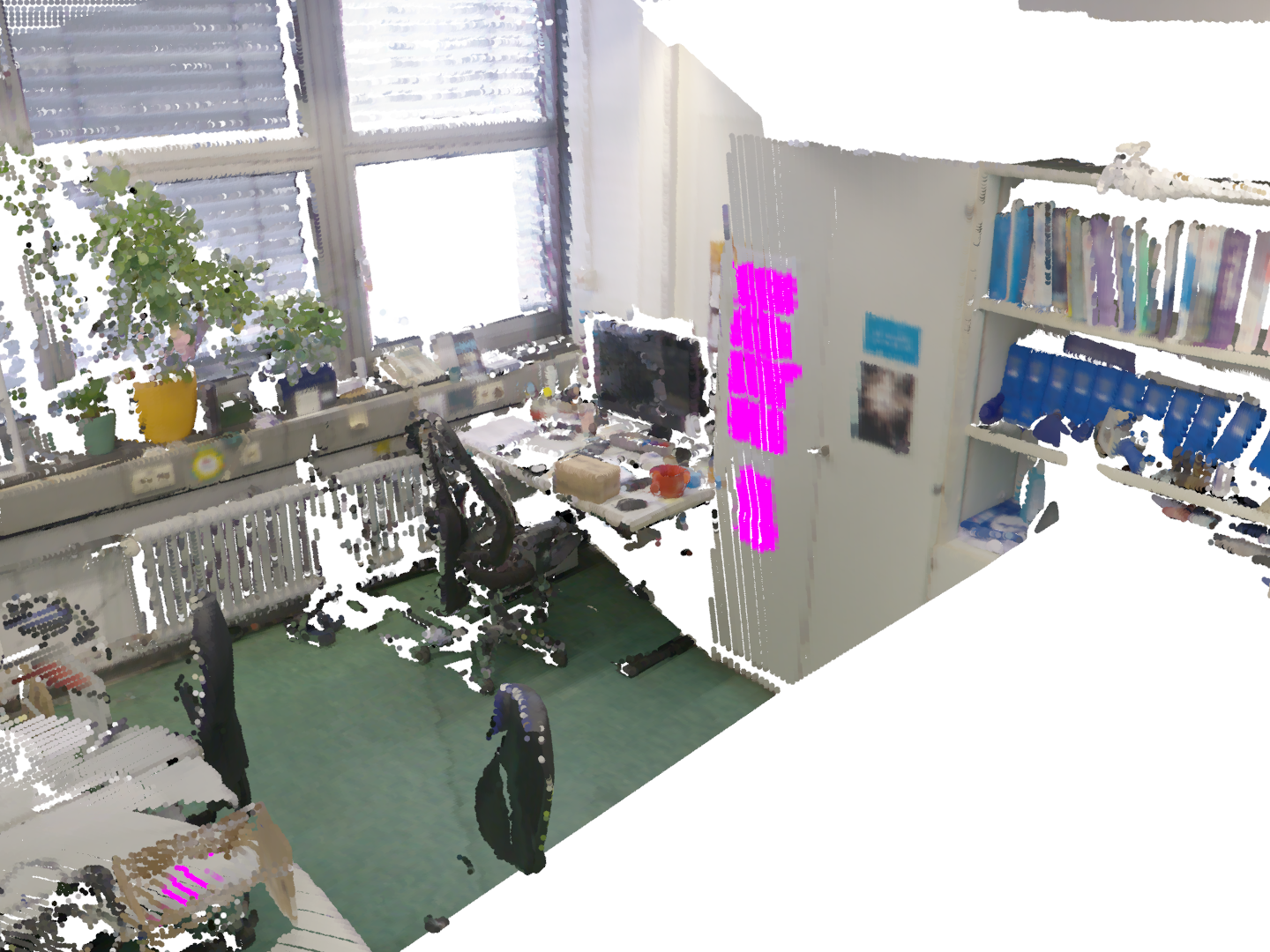}
& \includegraphics[width=0.128\linewidth]{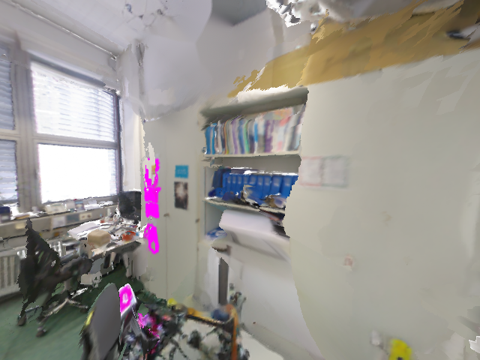}
& \includegraphics[width=0.128\linewidth]{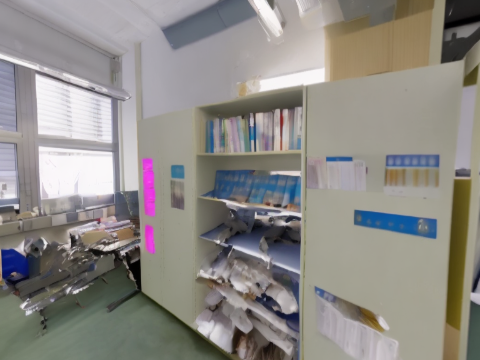}
& \includegraphics[width=0.128\linewidth]{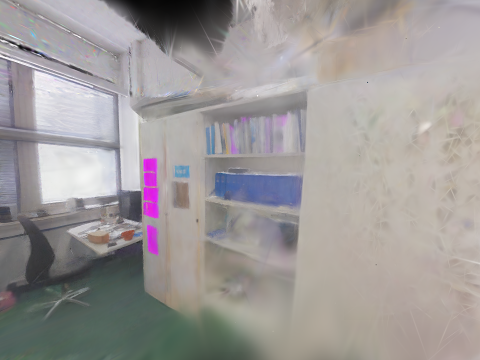}
& \includegraphics[width=0.128\linewidth]{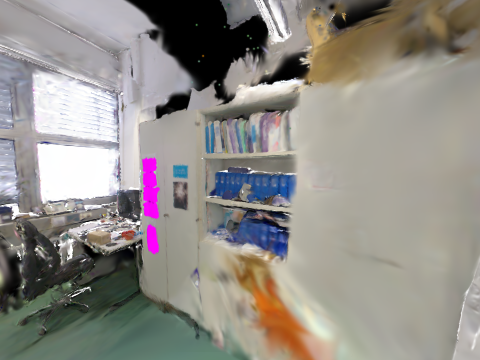}
& \includegraphics[width=0.128\linewidth]{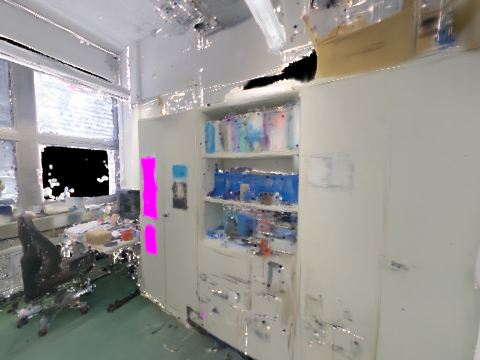}
& \includegraphics[width=0.128\linewidth]{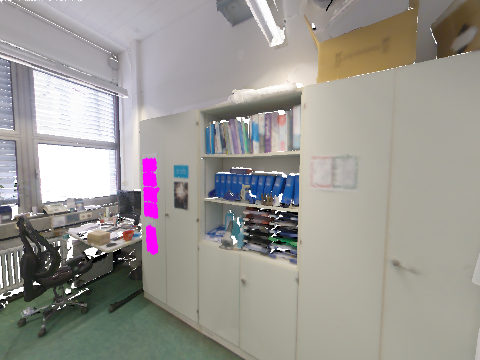}

\end{tabular*}
\vspace{-0.07in}
\caption{Qualitative comparison of appearance completion.}
\label{fig:rendered_images}
\end{center}
\vspace{-0.02in}
\end{figure}
\endgroup
\begingroup
\begin{figure}[!t]
\begin{center}
\setlength{\tabcolsep}{2pt}
\renewcommand{\arraystretch}{0.8}  
\begin{tabular*}{\linewidth}{@{}c c c c c c c c@{}}

& {\scriptsize Partial Scan} & {\scriptsize GenRC} & {\scriptsize  ViewCrafter} & {\scriptsize GenFusion} & {\scriptsize G4Splat} & {\scriptsize InvisiSplat (Ours)} & {\scriptsize GT} \\

\multirow{1}{*}[2.1em]
{
  \rotatebox{90}{\scriptsize View 1}
}
& \includegraphics[width=0.128\linewidth]{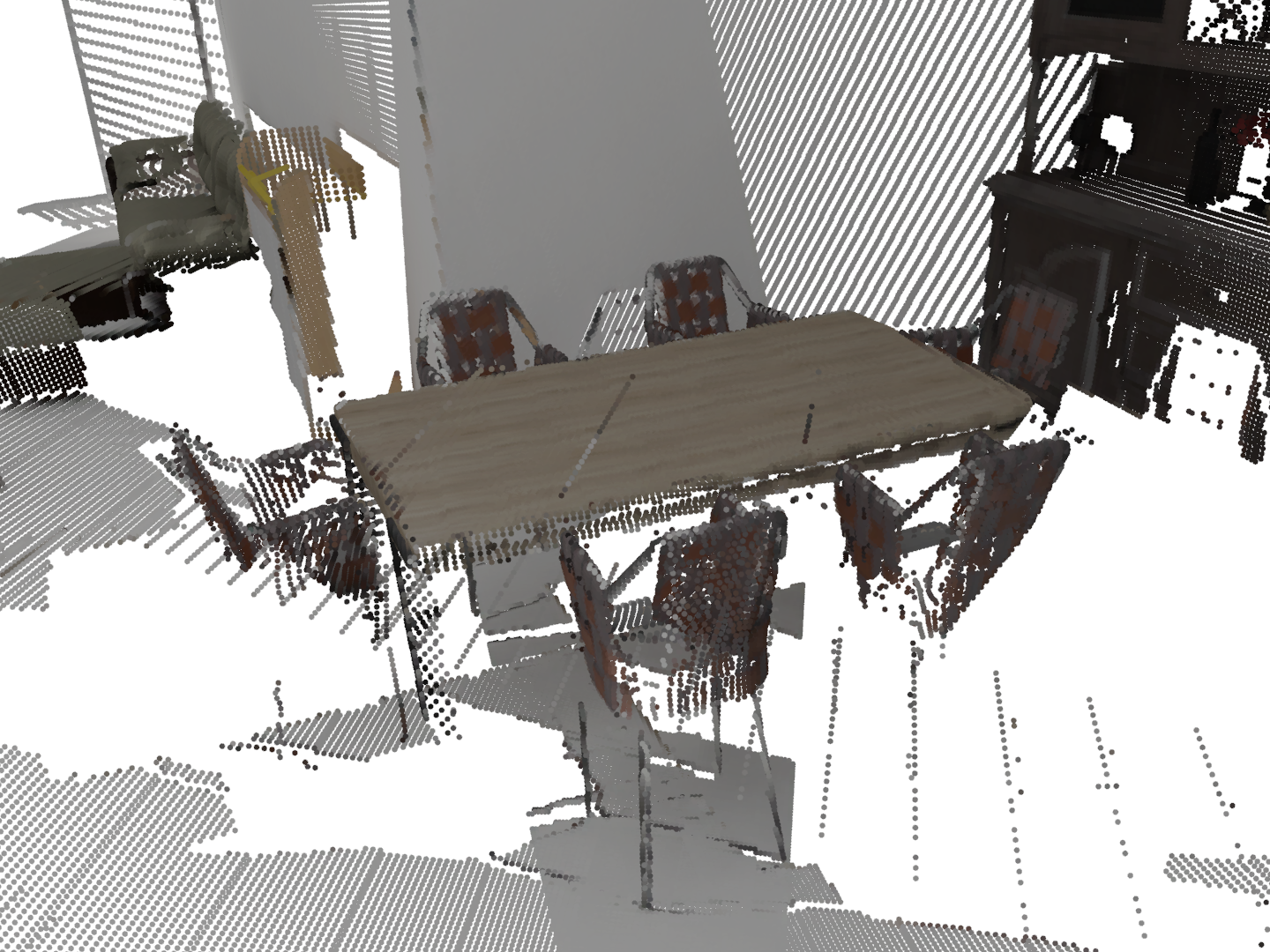}
& \includegraphics[width=0.128\linewidth]{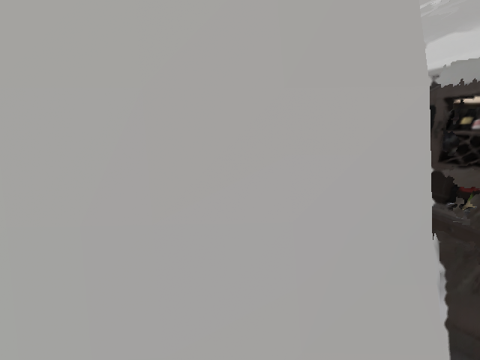}
& \includegraphics[width=0.128\linewidth]{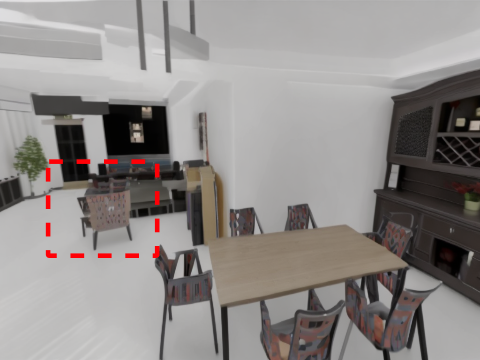}
& \includegraphics[width=0.128\linewidth]{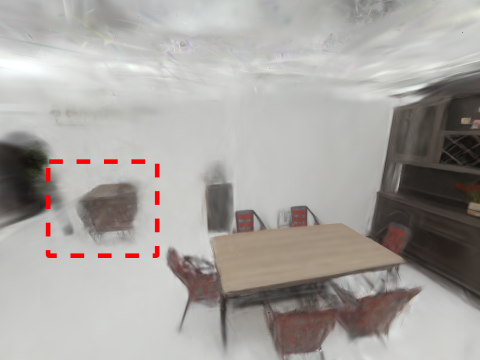}
& \includegraphics[width=0.128\linewidth]{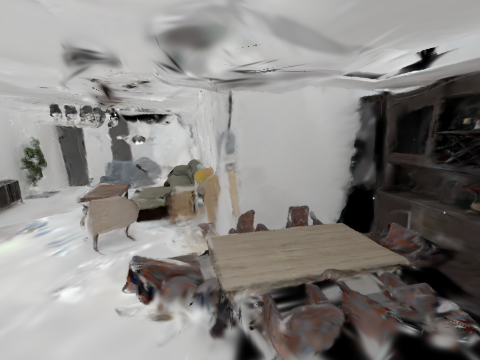}
& \includegraphics[width=0.128\linewidth]{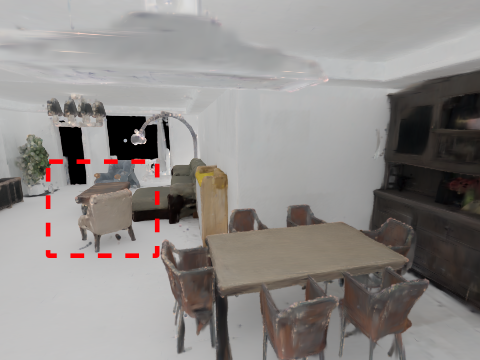}
& \includegraphics[width=0.128\linewidth]{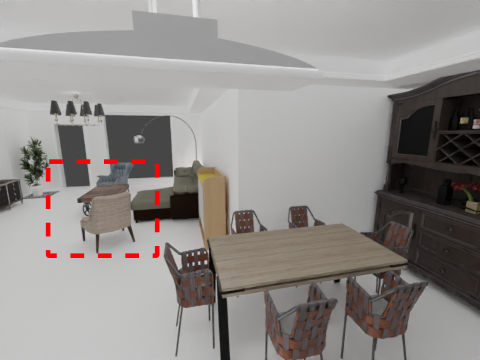}
\\

\multirow{1}{*}[2.1em]
{
  \rotatebox{90}{\scriptsize View 2}
}
& \includegraphics[width=0.128\linewidth]{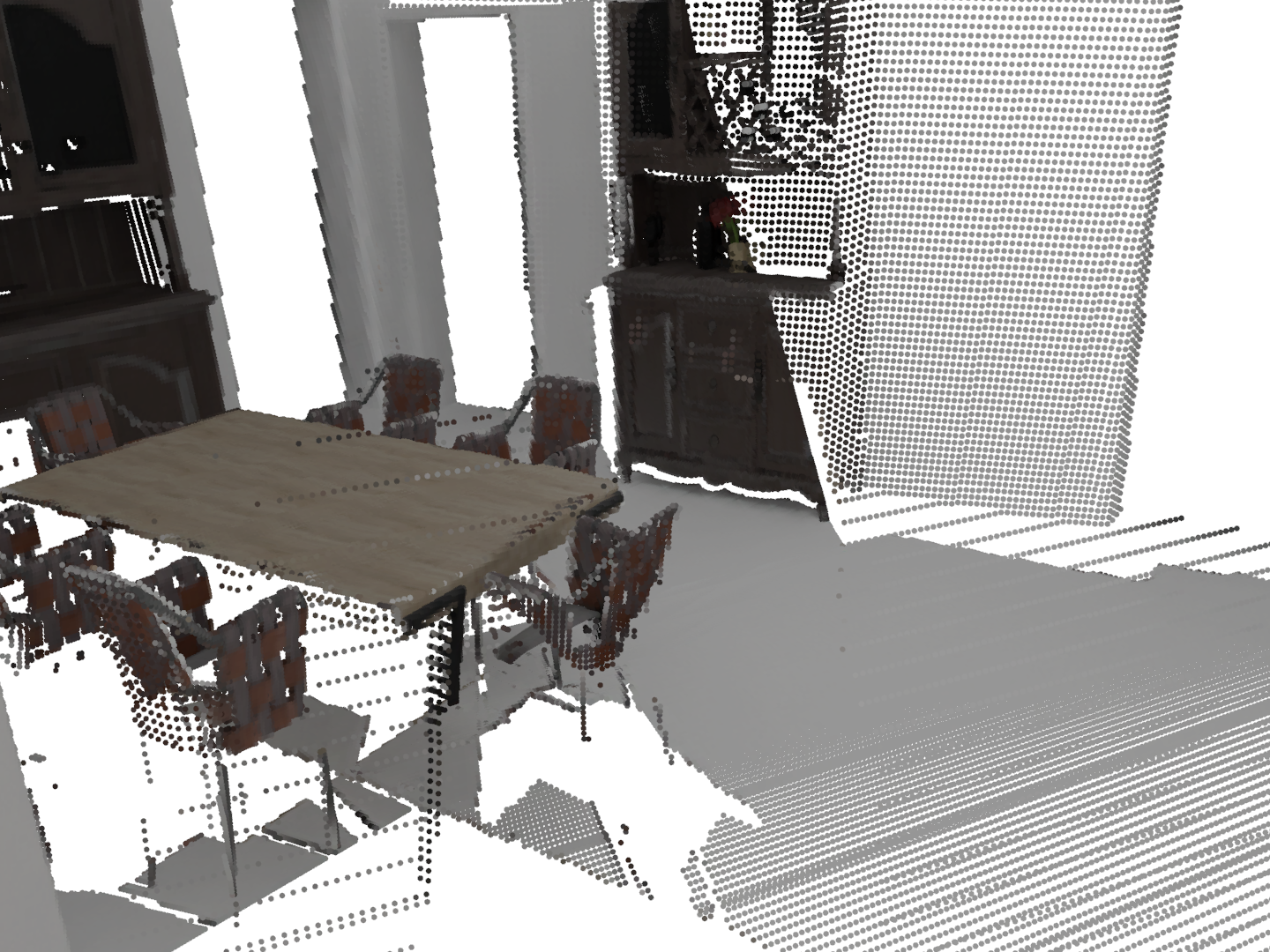}
& \includegraphics[width=0.128\linewidth]{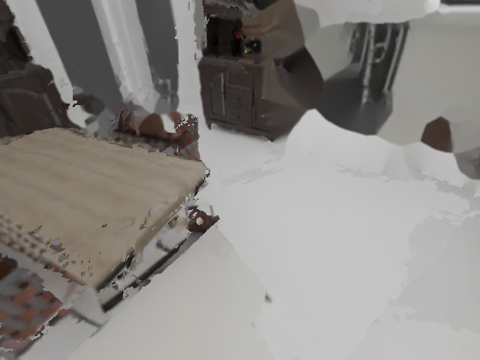}
& \includegraphics[width=0.128\linewidth]{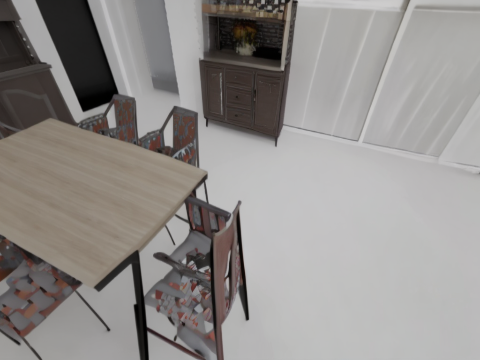}
& \includegraphics[width=0.128\linewidth]{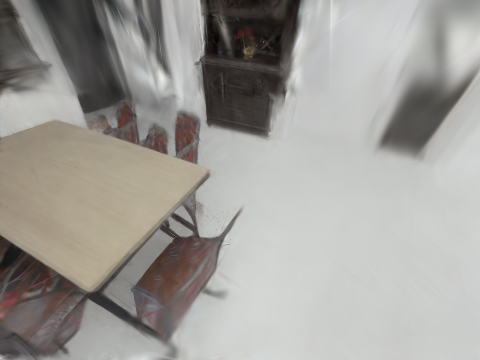}
& \includegraphics[width=0.128\linewidth]{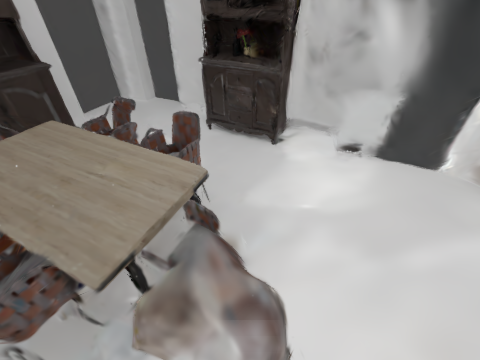}
& \includegraphics[width=0.128\linewidth]{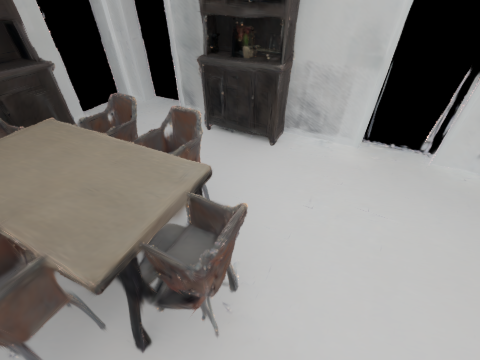}
& \includegraphics[width=0.128\linewidth]{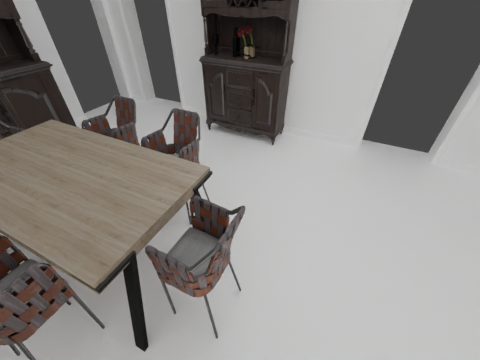}
\\

\multirow{2}{*}[2.1em]
{
  \rotatebox{90}{\scriptsize View 3}
}
& \includegraphics[width=0.128\linewidth]{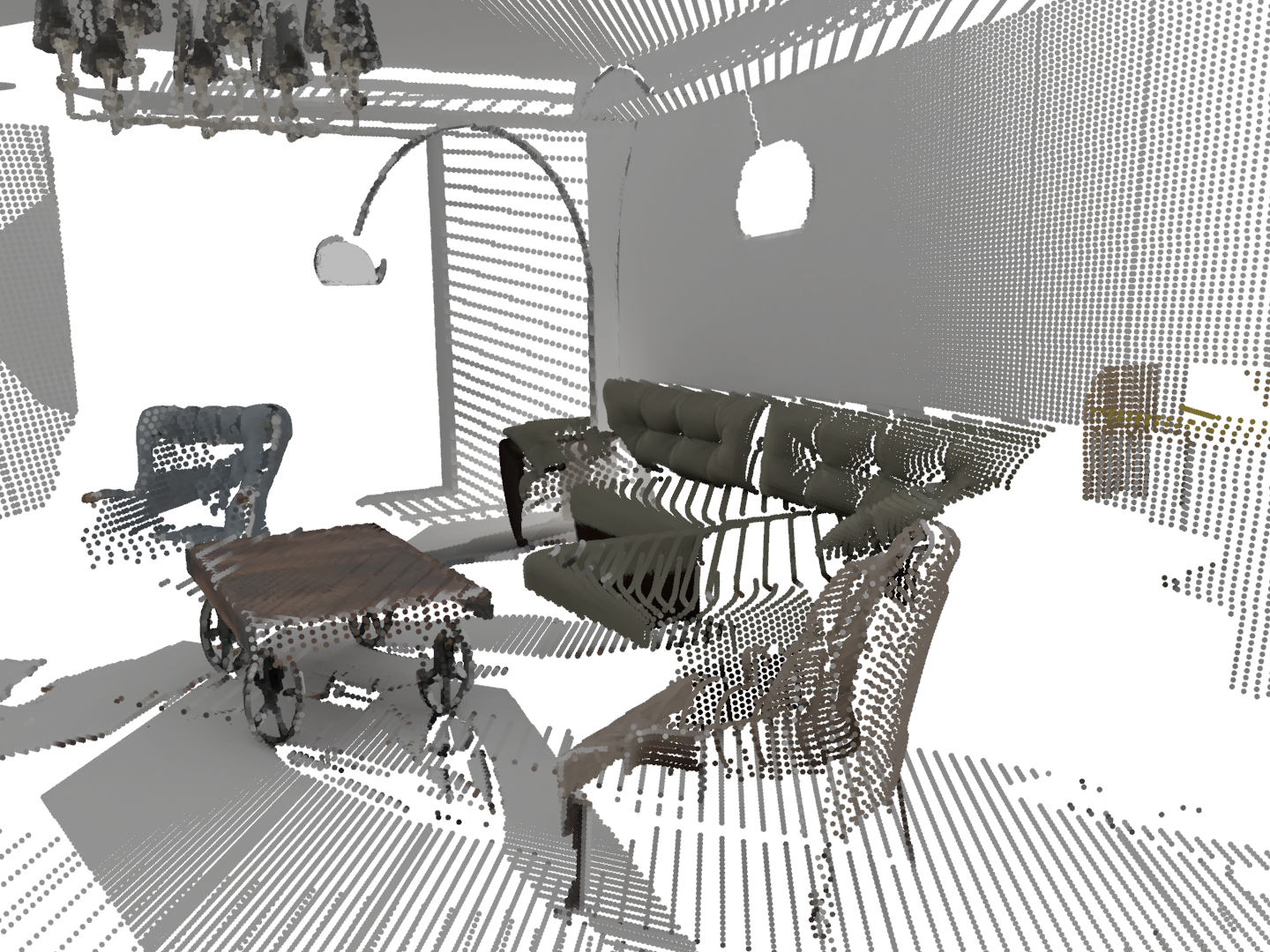}
& \includegraphics[width=0.128\linewidth]{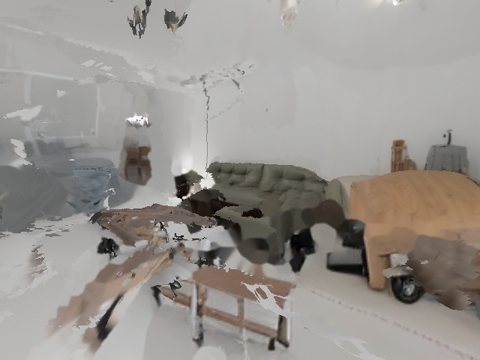}
& \includegraphics[width=0.128\linewidth]{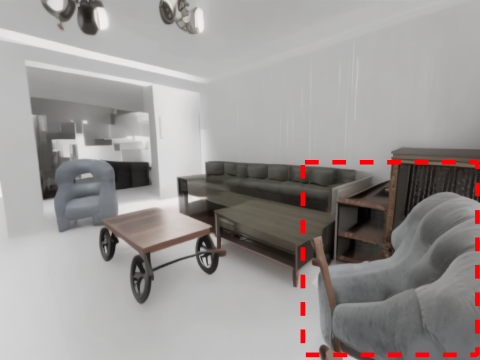}
& \includegraphics[width=0.128\linewidth]{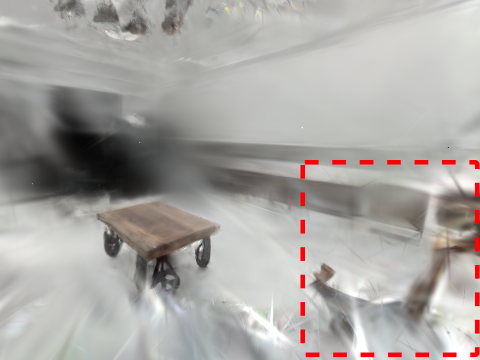}
& \includegraphics[width=0.128\linewidth]{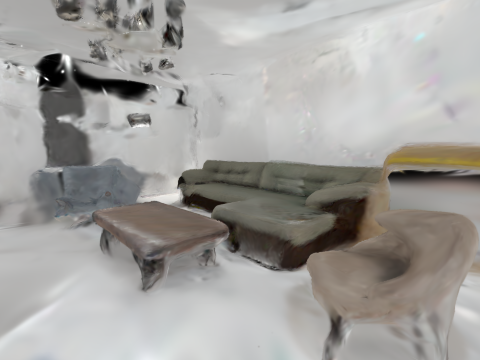}
& \includegraphics[width=0.128\linewidth]{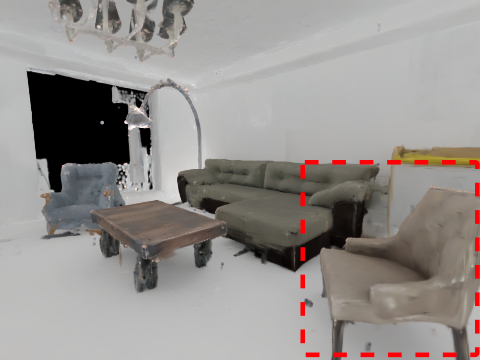}
& \includegraphics[width=0.128\linewidth]{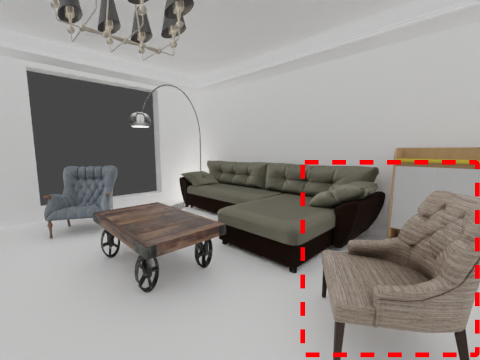}
\\

\end{tabular*}
\vspace{-0.07in}
\caption{Qualitative comparison of multi-view consistency. ViewCrafter and GenFusion generate chairs inconsistently from different views.} 
\label{fig:rendered_multi_view}
\end{center}
\vskip -0.05in
\end{figure}
\endgroup

\noindent \textbf{Multi-view consistency}
Our method achieves strong multi-view consistency by completing both geometry and appearance directly in 3D. In particular, we obtain the best MEt3R score on 3D-FRONT (Table~\ref{tab:threedfront}) and the second best MEt3R score on ScanNet++ (Table~\ref{tab:scannetplusplus}) and Replica (Table~\ref{tab:replica}), slightly behind GenRC.
GenRC also benefits from strong consistency due to panoramic inpainting, though artifacts in its reconstructed meshes can still produce rendering inconsistencies as shown in Fig.~\ref{fig:rendered_multi_view}. On the other hand, video diffusion-based methods such as ViewCrafter and GenFusion exhibit poor consistency, reflected by their high MEt3R scores. 
In Fig.~\ref{fig:rendered_multi_view}, we demonstrate this qualitatively, where the geometry and appearance of objects in the background of view 1 change as they come into the foreground in view 3. In contrast, our method maintains visually consistent geometry and appearance across views.

\noindent \textbf{Ablations}
Table~\ref{tab:ablations} presents ablations on the architecture and training framework of \methodname. Starting from a fully global attention-based flow transformer similar to DiT \cite{peebles2023scalable}, we incrementally add our proposed components. Introducing local attention improves missing geometry completion (M-OCD) and L1 depth error by 13\% and 30\%, respectively, while also substantially improving appearance metrics, highlighting the importance of local geometric reasoning for high-fidelity completion and rendering. DINO conditioning provides useful semantic cues, while learning OT flows can produce straighter sampling trajectories,  both of which we find improves geometry and appearance. Finally, our weighted flow loss emphasizes fine-grained object geometry over simple structures such as walls, further improving M-OCD by 8\%, LPIPS by 9\%, and multi-view consistency by 4\%. 

\begin{figure}[!t]
\centering
\setlength{\tabcolsep}{1pt}
\renewcommand{\arraystretch}{0.8}
\begin{tabular}{@{}ccccc@{}}

{{\small \shortstack{Global\\ Attention}}} & {\small {\shortstack{+ Local\\ Attention}}} & {\small {\shortstack{+ DINO\\ Conditioning}}} & {\small {\shortstack{+ OT\\ Flows}}} & {\small {\shortstack{+ Weighted\\ Flow Loss}}} \\

\includegraphics[width=0.17\linewidth]{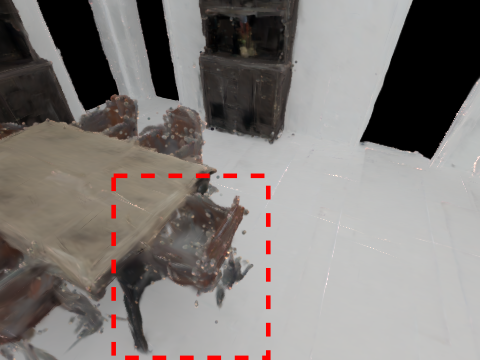}
& \includegraphics[width=0.17\linewidth]{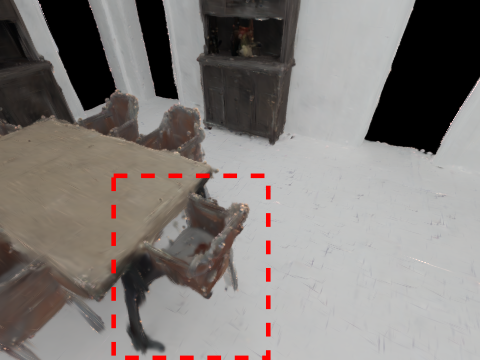}
& \includegraphics[width=0.17\linewidth]{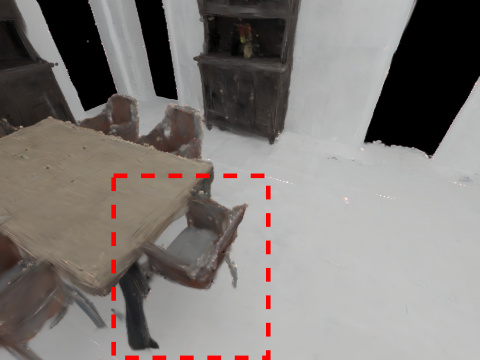}
& \includegraphics[width=0.17\linewidth]{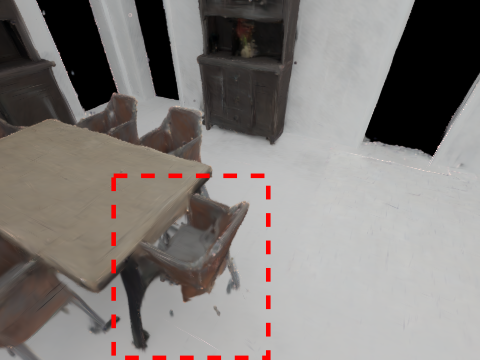}
& \includegraphics[width=0.17\linewidth]{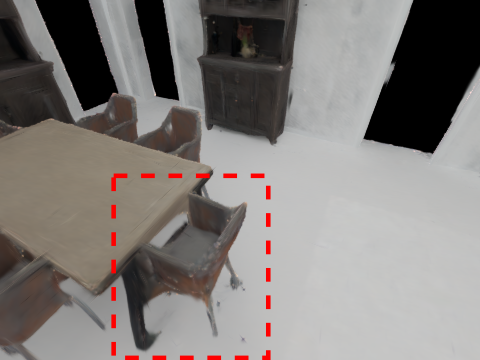}
\\

\includegraphics[width=0.17\linewidth]{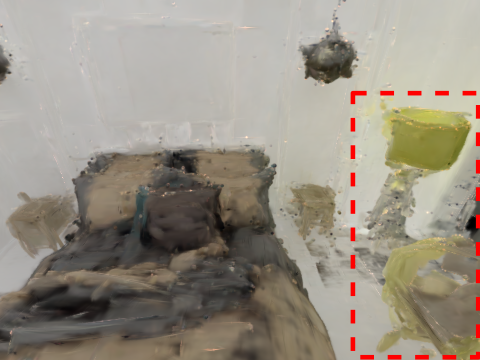}
& \includegraphics[width=0.17\linewidth]{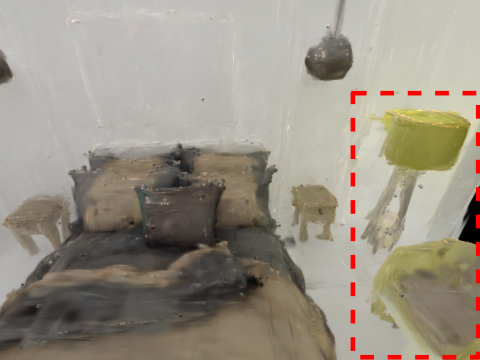}
& \includegraphics[width=0.17\linewidth]{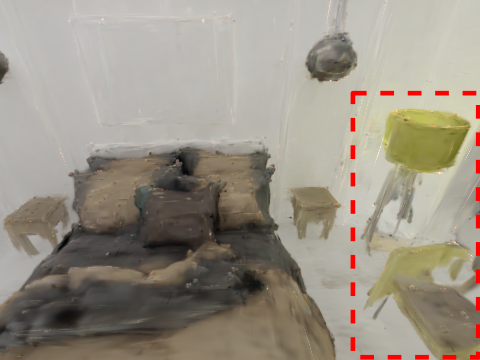}
& \includegraphics[width=0.17\linewidth]{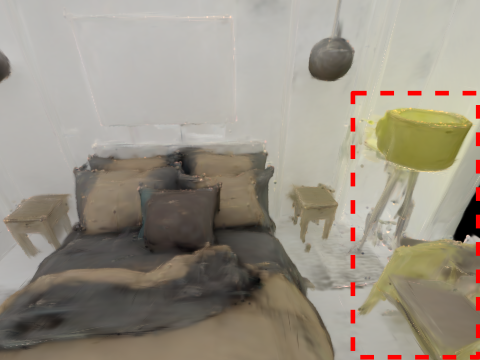}
& \includegraphics[width=0.17\linewidth]{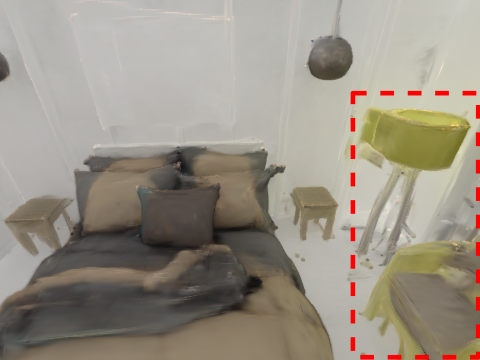}

\end{tabular}
\caption{Qualitative comparison of our ablated point flow model.}
\label{fig:flow_ablation}
\end{figure}

In Fig.~\ref{fig:flow_ablation}, we present a qualitative comparison of our point flow model ablations. While the fully global attention based flow transformer model is able to move point mass to the correct locations, it struggles to form actual surfaces, leading to more complex objects being represented as blobs. Adding in local attention helps our flow transformer reason about local structures, which we observe helps form surfaces with fine geometric structure for objects that were originally blob like. Semantic information provided by conditioning the model on DINO features further helps with distinguishing objects that are close to each other, leading to sharper object boundaries, as shown with the chair and table in row 1 of Fig.~\ref{fig:flow_ablation}. Furthermore, learning optimal transport (OT) flows can produce straighter sampling trajectory curvatures, which we observe can lead to better generation quality, such as in row 2 where legs of the standing lamp and chair are captured. Finally, adding in our weighted flow loss helps prioritize reconstructing objects and their thin geometric structures. We observe that this improves object sharpness while also helping recover thin structures that were previously missing, such as the back left leg of the chair in row 1 of Fig.~\ref{fig:flow_ablation}.

\begin{table}[!t]
\caption{Point flow model architecture and training ablations.}
\label{tab:ablations}
\scriptsize
\begin{center}
    \begin{tabular}{l c c c c @{\hspace{1.5em}} c c c @{\hspace{1.5em}} c}
    \toprule
    & \multicolumn{4}{c@{\hspace{1.5em}}}{Geometry} & \multicolumn{3}{c@{\hspace{1.5em}}}{Appearance} & Consistency \\
    \cmidrule(r{1.5em}){2-5} \cmidrule(r{1.5em}){6-8}  \cmidrule(r){9-9}
    & CD $\downarrow$ & P-OCD $\downarrow$ & M-OCD $\downarrow$ & L1 $\downarrow$ & PSNR $\uparrow$ & SSIM $\uparrow$ & LPIPS $\downarrow$ & MEt3R $\downarrow$ \\
    \midrule
    Global Attention & 0.0485 & 0.0004 & 0.0474 & 0.1727 & 16.78 & 0.6630 & 0.4713 & 0.5313 \\
    + Local Attention & 0.0463 & 0.0004 & 0.0410 & 0.1200 & 18.10 & 0.7115 & 0.4414 & 0.5338 \\
    + DINO Conditioning & 0.0422 & \textbf{0.0003} & 0.0394 & 0.1052 & 18.41 & 0.7210 & 0.4269 & 0.5238 \\
    + OT Flow & \textbf{0.0404} & \textbf{0.0003} & 0.0370 & \textbf{0.0876} & 18.81 & 0.7363 & 0.3944 & 0.5258 \\
    + Weighted Loss & 0.0408 & \textbf{0.0003} & \textbf{0.0338} & 0.0931 & \textbf{19.05} & \textbf{0.7505} & \textbf{0.3581} & \textbf{0.5007} \\
    \bottomrule
    \end{tabular}
\end{center}
\vskip -0.02in
\end{table}

\section{Conclusion}
\vspace{-0.03in}
\label{sec:conclusion}
We present a novel framework, InvisiSplat, for joint geometry and appearance scene completion from sparse RGB-D observations. The approach consists of two stages, a Gaussian Splat VAE for learning a point cloud encoder and a decoder to predict Gaussian Splat parameters, as well as a second stage that features a two-step flow model that learns to generate samples conditioned on the point cloud latents. Different from other approaches that use implicit tokens or image/text latents, we condition on the point cloud latents which allowed for alternating local 3D attention and global attention. This balanced the needs for precise local geometry and large-scale spatial context and significantly outperformed using only global attention on both geometry and rendering metrics. By performing completion directly in 3D space, our approach naturally handles occlusion, is geometrically consistent across viewpoints, and can respect the partially observed geometry. Across several indoor datasets, we demonstrate that our method produces $33\% - 93\%$ higher fidelity 3D geometry over prior work while attaining competitive performance on appearance metrics when compared to existing approaches. 

Currently, our method is limited to indoor scenes due to the lack of available outdoor training data for geometry completion. Existing outdoor datasets primarily support reconstruction and lack the complete ground-truth geometry, including occluded or unobserved regions, needed for this task. Moreover, our approach is limited to completing the missing content in and around the partially observed regions present in the input views. Our method is not suited for extreme viewpoint changes that require complete hallucination of scene content (e.g., when no partially observed content lies within the viewing frustum) nor does it support infinite world generation.

\begin{ack}
This work was partially supported by NSF grants
1751402 and 2321851, the DARPA TIAMAT grant
HR0011-24-9-0423 and AFRL contract FA8750-23-C-0519. The authors acknowledge the National Artificial Intelligence Research Resource (NAIRR) Pilot project NAIRR240433 and an NVIDIA Academic Grant for supporting partially the computing resources. 
\end{ack}

\bibliographystyle{unsrt}
\bibliography{main}


\appendix

\section{Appendix overview}
\label{sec:sup_overview}
\begin{itemize}
    \item Model details (Section~\ref{sec:sup_model_details}): we provide more details of our model architecture
    \item Evaluation setup (Section~\ref{sec:sup_evaluation}): we provide more details about our evaluation setup
    \item Results (Section~\ref{sec:sup_results}): we share more results and ablations of our method
\end{itemize}

\section{Model details}
\label{sec:sup_model_details}

\subsection{Gaussian Splat VAE}

\paragraph{Encoder} Our VAE encoder is based on the encoder proposed in \cite{khademipoint}, consisting of $3$ downsampling blocks with PointConv \cite{wu2019pointconv} layers for feature interpolation and aggregation. For downsampling point clouds in our first two downsampling blocks, we use grid subsampling with voxel sizes of $0.02$ and $0.04$ for layers 1 and 2, respectively. In the final downsampling layer, we perform furthest point sampling to sample a fixed point set size of $N_{sparse}=2048$ points. The final downsampled $N_{sparse}$ points serve as the size of our point cloud latent, and is the point set size that our flow models aim to generate. For PointConv layers, we use k-nearest neighbors for neighborhood sampling and set $k=16$.

\paragraph{Decoder} Our VAE decoder aims to reconstruct a dense point cloud $\mathbf{\hat{P}}_{dense} \in \mathbb{R}^{N_{dense} \times 3}$ with features $\mathbf{F}_{3} \in \mathbb{R}^{N_{dense} \times C}$ from a point cloud latent with points $\mathbf{P}_{sparse} \in \mathbb{R}^{N_{sparse} \times 3}$ and features $\mathbf{F}_{latent} \in \mathbb{R}^{N_{sparse} \times d}$. The decoder operates in a coarse-to-fine fashion, consisting of $3$ upsampling blocks, where each block upsamples the point cloud by a factor of $r=2$ to produce the final dense point cloud with $N_{dense}=16384$ points. For the local attention and Upsample Transformer \cite{zhou2022seedformer} layer used in our upsampling blocks, we use a neighborhood size of $k=16$ points. For the global attention in our upsampling blocks, we use multi-head attention with $h=4$ heads. We set $C=256$ for the dimension size of the final upsampled features $\mathbf{F}_{3}$.

\paragraph{Gaussian Prediction Head} Our Gaussian Prediction Head aims to generate Gaussian Splat parameters from the final upsampled point and feature set $(\mathbf{\hat{P}}_{dense}, \mathbf{F}_{3})$. We choose to use 2DGS \cite{huang20242d} as our Gaussian splat parameterization, where each Gaussian $\mathbf{g}_{k} \in \mathcal{G}$ is parameterized by its central point $\mathbf{p}_{k}$, two principal tangential vectors $\mathbf{t}^{u}_{k}$ and $\mathbf{t}^{v}_{k}$ for orientation, a scaling vector $\mathbf{s}_{k}=(s^{u}_{k}, s^{v}_{k})$, an opacity $\alpha_{k}$, and view-dependent appearance $\mathbf{c}_{k}$ parameterized by Spherical Harmonics. Each 2D Gaussian parameter (position, scale, rotation, opacity, and color) is predicted by a separate $2$ layer MLP. 

\subsection{Generative point completion}

\paragraph{Flow model} Both our point flow and latent flow model use the same local-global flow transformer architecture. Throughout our entire local-global flow transformer, a token dimension size of $768$ is used. In our global block, we use multi-head global attention for both self attention and cross attention, where we set $h=8$ for the number of heads. In our local block, we set the neighborhood size to $k=16$ points in our PointTransformer layers \cite{zhao2021point}.

\paragraph{Optimal Transport (OT) flows} For training our point flow model, we construct Optimal Transport (OT) flows between Gaussian noise distribution and our data distribution. In practice, we compute the approximate optimal transport using the Earth Mover's Distance (EMD) from the Python Optimal Transport (POT) package \cite{flamary2021pot}. Specifically, given a Gaussian noise point cloud $\mathbf{P}_{noise} = [ \mathbf{p}_{0}^{1}, \dots, \mathbf{p}_{0}^{N_{sparse}}]$ and a complete target point cloud $\mathbf{P}_{clean} = [\mathbf{p}_{1}^{1}, \dots, \mathbf{p}_{1}^{N_{sparse}}]$, we solve the assignment problem:
\begin{align}
     \phi^{*} = \argmin_{\phi \in \Phi} \sum_{i=1}^{N_{sparse}} \| \mathbf{p}_{1}^{i} - \mathbf{p}_{0}^{\phi(i)} \|_{2}
\end{align}
where $\Phi$ is the set of all permutations. The optimal assignment $\phi^{*}$ is used to reorder the Gaussian noise point cloud as $\mathbf{\tilde{P}}_{noise} = [\mathbf{p}_{0}^{\phi^{*}(1)}, \dots , \mathbf{p}_{0}^{\phi^{*}(N_{sparse})}]$. Training samples are then constructed via linear interpolation between $\mathbf{\tilde{P}}_{noise}$ and $\mathbf{P}_{clean}$. At inference, we do not reorder Gaussian noise $\mathbf{P}_{noise}$, and directly run our ODE solver to predict coarse completion $\mathbf{\hat{P}}_{clean}$.

We note that we only apply OT flows to our point flow model and use regular conditional flow matching (CFM) for the latent flow model. Since points have 3D coordinates, CFM can match points with far-away noise samples even when closer ones exist, producing long, intersecting ODE trajectories. OT coupling straightens and shortens these trajectories and reduces variance in the learned vector field, directly benefiting point denoising. In contrast, the latent flow model denoises features anchored to a fixed point cloud, much like latent diffusion for images denoises features at fixed pixel positions, a setting where CFM is known to perform well. OT could in principle be applied to the latents, but the higher-dimensional feature space yields noisier, less reliable couplings at higher cost, so we use CFM instead.

\paragraph{Weighted flow objective} 
To encourage accurate reconstruction of semantically meaningful structures by our point flow model, we apply a weighting to the conditional flow-matching objective as:
\begin{align}
    \label{eq:weighted_cfm}
    \mathcal{L}_{CFM} = \mathbb{E}_{t, \mathbf{x}_{0}, \mathbf{x}_{1}} \left[ w(\mathbf{x}_{1})\| \mathbf{v_{\theta}}(\mathbf{x}_{t}, t) - (\mathbf{x}_{1} - \mathbf{x}_{0})\|^{2} \right]
\end{align} 
where $w(\mathbf{x}_{1})$ corresponds to a per sample weighting meant to boost foreground objects and their thin structures. Specifically, we denote a sample $\mathbf{x}_{1}$ from our complete point cloud target distribution as a point $\mathbf{p}_{1}^{i} \in \mathbf{P}_{clean}$ and its corresponding sample weight $w(\mathbf{x}_{1})$ as $w^{i}$, where:
\begin{align}
    w^{i} & = w_{fg}^{i} \cdot w_{density}^{i} \\
    w_{fg}^{i} & = \begin{cases}
                             \max(1, (N_{bg} / N_{fg})^{\alpha}) & \text{if $\mathbf{p}_{1}^{i}$ in foreground} \\
                             1 & \text{otherwise}
                           \end{cases} \label{eq:foreground} \\
    w_{density}^{i} & = \left( \frac{1}{| N(\mathbf{p}_{1}^{i})|}\sum_{j \in N(\mathbf{p}_{1}^{i})}{\| \mathbf{p}_{1}^{i} - \mathbf{p}_{1}^{j}\|_{2}} \right)^{\beta} \label{eq:density}
\end{align}
To compute whether a point is in the foreground or background as well as the total the number of background points $N_{bg}$ and foreground points $N_{fg}$ in \cref{eq:foreground}, we use the associated ground truth instance labels that we have for each target point cloud $\mathbf{P}_{clean}$. For our experiments, we set $\alpha = 0.5$, $\beta = 0.5$, and define a fixed neighborhood size of $|N(\mathbf{p}_{1}^{i})|=12$ for computing \cref{eq:density}.

\paragraph{Classifier Free Guidance (CFG)} For both flow models, we utilize Classifier Free Guidance (CFG). During training, we use a drop rate of $0.1$ on the point cloud conditions. At inference, we use CFG scales of $4.0$ and $2.0$ on our point flow model for the 3D-Front and ScanNet++ dataset, respectively. For our latent flow model, we use a CFG scale of $2.5$ for both datasets.

\paragraph{Completing entire scenes} Due to memory constraints, we train our VAE and flow models on scene chunks rather than entire scenes. In our experiments, we define a scene chunk as a $2m \times 2m \times 2m$ cube. However, we note that a chunk size of $2m \times 2m \times 2m$ is rarely ever the size of the entire scene. To enable completion of entire scenes at inference, we sample anchor points from the partially observed geometry and generate completions of the $2m \times 2m \times 2m$ scene chunk surrounding each anchor point. For anchor point sampling, we perform grid subsampling of the partially observed geometry using a voxel size of $1.0m$. 

Consistency at chunk boundaries is encouraged by our conditioning setup: while each chunk generates completions for a $2m \times 2m \times 2m$ region, the conditioning context is drawn from the larger partially observed volume surrounding that same chunk center. This gives each chunk visibility of observed geometry beyond its own generation boundary, directly informing the flow model of structure just outside the region it generates. For large objects spanning multiple chunks, neighboring chunks are conditioned on overlapping real observations of that object, encouraging their completions to agree in the shared region. We note this is not a formal guarantee for consistency across multiple chunks, however, we did not observe this to be a significant practical issue in our qualitative results.

\section{Evaluation setup}
\label{sec:sup_evaluation}
In this section, we discuss more about the dataset, baselines, and metrics used in our evaluation setup.

\subsection{Dataset}
For training and evaluation, we use a mix of real and synthetic indoor scene data For real scene data, we use the ScanNet++ dataset \cite{yeshwanth2023scannet++}, where each scene consists of RGB images, metric depth maps, metric camera poses, and a densely reconstructed scene mesh. For synthetic data, we use the 3D-FRONT dataset \cite{fu20213dfuture, fu20213dfront}, which consists of textured CAD objects placed in room layout orientations. We additionally process the 3D-FRONT meshes by rendering images and depth maps from random camera poses. For our experiments, we resize all images and depth maps to $480 \times 360$. 

Access to both datasets was obtained by requesting and gaining approval through their official channels. ScanNet++ licensing falls under their \textit{ScanNet++ Terms of Use} and the 3D-FRONT dataset is licensed under \textit{CC-BY-SA-NC 4.0}.

\subsection{Baselines}
We note that the input assumptions differ across methods. Our method and GenRC \cite{li2024genrc} take posed RGB-D images as input, GenFusion \cite{wu2025genfusion} and G4Splat \cite{ni2026g4splat} take posed RGB images, and ViewCrafter \cite{yu2025viewcrafter} takes unposed RGB images. Consequently, each method constructs the partial input point cloud using different initialization procedures: GenFusion performs structure-from-motion, G4Splat uses MASt3R \cite{leroy2024grounding}, and ViewCrafter uses DUSt3R \cite{wang2024dust3r}. To ensure a fair comparison, we modify each method to use the same input setup as ours. Specifically, we provide posed RGB-D images as input and construct the partial input point cloud by directly backprojecting all input views into the 3D world coordinate system using their poses and depths. This removes the possibility that performance differences arise from weaker geometry initialization (e.g., we observed that DUSt3R and MASt3R produced poor reconstructions on our input views).

\subsection{Metrics}
We formally define some of the geometry reconstruction metrics used in our evaluation. All metrics are computed on point clouds. To standardize point density across methods, we grid subsample all point clouds to a $2cm$ voxel resolution prior to evaluation. For methods that produce meshes as output, such as GenRC \cite{li2024genrc} and G4Splat \cite{ni2026g4splat}, we densely sample $500,000$ points from the mesh surface before performing grid subsampling.

\paragraph{Chamfer Distance}
We use the symmetric Chamfer distance (CD) to measure overall completion and reconstruction quality. 
Given two point clouds $\mathbf{P} \in \mathbb{R}^{N \times 3}$ and $\mathbf{Q} \in \mathbb{R}^{M \times 3}$, the 
symmetric Chamfer distance is defined as:
\begin{align}
    \label{eq:cd}
    CD(\mathbf{P}, \mathbf{Q}) = \frac{1}{|\mathbf{P}|}\sum_{\mathbf{x} \in \mathbf{P}}{ \min_{\mathbf{y} \in \mathbf{Q}}{ \| \mathbf{x} - \mathbf{y} \|_{2}^{2} }} +
        \frac{1}{|\mathbf{Q}|}\sum_{\mathbf{y} \in \mathbf{Q}}{ \min_{\mathbf{x} \in \mathbf{P}}{ \| \mathbf{x} - \mathbf{y} \|_{2}^{2} }}
\end{align}

\paragraph{Partial Reconstruction Quality (P-OCD)}
To evaluate how well the partial input was respected in the final reconstruction, we measure the one-sided 
Chamfer distance (OCD) between the partial geometry that was observed by the input views and the predicted geometry.
Given two point clouds $\mathbf{P} \in \mathbb{R}^{N \times 3}$ and $\mathbf{Q} \in \mathbb{R}^{M \times 3}$, the 
one-sided Chamfer distance is defined as:
\begin{align}
    \label{eq:ocd}
    OCD(\mathbf{P}, \mathbf{Q}) = \frac{1}{|\mathbf{P}|}\sum_{\mathbf{x} \in \mathbf{P}}{ \min_{\mathbf{y} \in \mathbf{Q}}{ \| \mathbf{x} - \mathbf{y} \|_{2}^{2} }}
\end{align}
Partial reconstruction quality (P-OCD) is then defined as computing the one-sided Chamfer distance with $\mathbf{P}$ representing the partial input point cloud and $\mathbf{Q}$ representing the predicted complete point cloud.

\paragraph{Missing Completion Quality (M-OCD)}
While symmetric Chamfer distance measures completion quality, it may be skewed by partial reconstruction quality as well as hallucinated geometry that is plausible but does not actually exist in the ground truth. Because of this, we aim to define a metric that solely measures how well the prediction respects the ground truth missing geometry without being influenced by geometry corresponding to the partial input or by extra hallucinated geometry. To accomplish this, we begin by extracting out the geometry that is missing in the partial input cloud from the ground truth complete point cloud. Specifically, we define $\mathbf{P}_{partial}$ to represent the partial point cloud and $\mathbf{P}_{complete}$ to represent the ground truth complete point cloud. We then define the missing point cloud $\mathbf{P}_{missing}$ as the set of points in $\mathbf{P}_{complete}$ whose nearest neighbor in $\mathbf{P}_{partial}$ is greater than some distance threshold $\tau$:
\begin{align}
    \mathbf{P}_{missing} = \{ \mathbf{p} \in \mathbf{P}_{complete} \, \left. \right| \, \min_{\mathbf{q} \in \mathbf{P}_{partial}}{ \| \mathbf{p} - \mathbf{q} \|_{2}} > \tau \}
\end{align}
where we set $\tau = 0.02$ (i.e., $2cm$). Missing completion quality (M-OCD) is then defined as computing the one-sided Chamfer distance in \cref{eq:ocd} with $\mathbf{P}$ representing the missing point cloud $\mathbf{P}_{missing}$ and $\mathbf{Q}$ representing the predicted complete point cloud.

\section{Results}
\label{sec:sup_results}
In this section, we present more quantitative and qualitative results of our method.

\subsection{Inference time}
We present the average inference time to complete a scene for each method in Table~\ref{tab:time}. GenFusion \cite{wu2025genfusion}
 and G4Splat \cite{ni2026g4splat} suffer from long inference times due to optimizing a 3DGS representation of the scene and performing this optimization several times. ViewCrafter \cite{yu2025viewcrafter} offers much faster inference times but does not produce a final 3D representation, as they only perform RGB video inpainting using a diffusion model. GenRC \cite{li2024genrc} offers inference times similar to ViewCrafter while also producing a 3D representation of the scene, but the quality of their final completed meshes are poor. Compared to GenFusion and G4Splat, our method offers a $2.5- 3\times$ improvement in inference speed. While our method is slightly slower than GenRC and ViewCrafter, our approach produces significantly better scene geometry than these methods. Moreover, we note that the inference speed of our method is dependent on the number of scene chunks we need to generate to complete the scene. On average, our scenes consist of 76 chunks per scene.

\begin{table}[!t]
\centering
\caption{Average inference time for scene completion.}
\begin{tabular}{c @{\hspace{1.25em}} c @{\hspace{1.25em}} c @{\hspace{1.25em}} c @{\hspace{1.25em}} c}
\toprule
GenRC \cite{li2024genrc} & ViewCrafter \cite{yu2025viewcrafter} & GenFusion \cite{wu2025genfusion} & G4Splat \cite{ni2026g4splat} & InvisiSplat (Ours) \\
\midrule
7\text{m}49\text{s} & 7\text{m}57\text{s} & 21\text{m}45\text{s} & 24\text{m}55\text{s} & 8\text{m}35\text{s} \\
\bottomrule
\end{tabular}
\label{tab:time}
\end{table}
\begin{figure}[!t]
\begin{center}
\setlength{\tabcolsep}{2pt}
\renewcommand{\arraystretch}{0.8}  
\begin{tabular*}{\linewidth}{c c c c c}

& Partial Scan & G4Splat & InvisiSplat (Ours) & GT \\

\multirow{2}{*}[1.3em]{
  \rotatebox{90}{3D-FRONT}
}
& \includegraphics[width=0.225\linewidth]{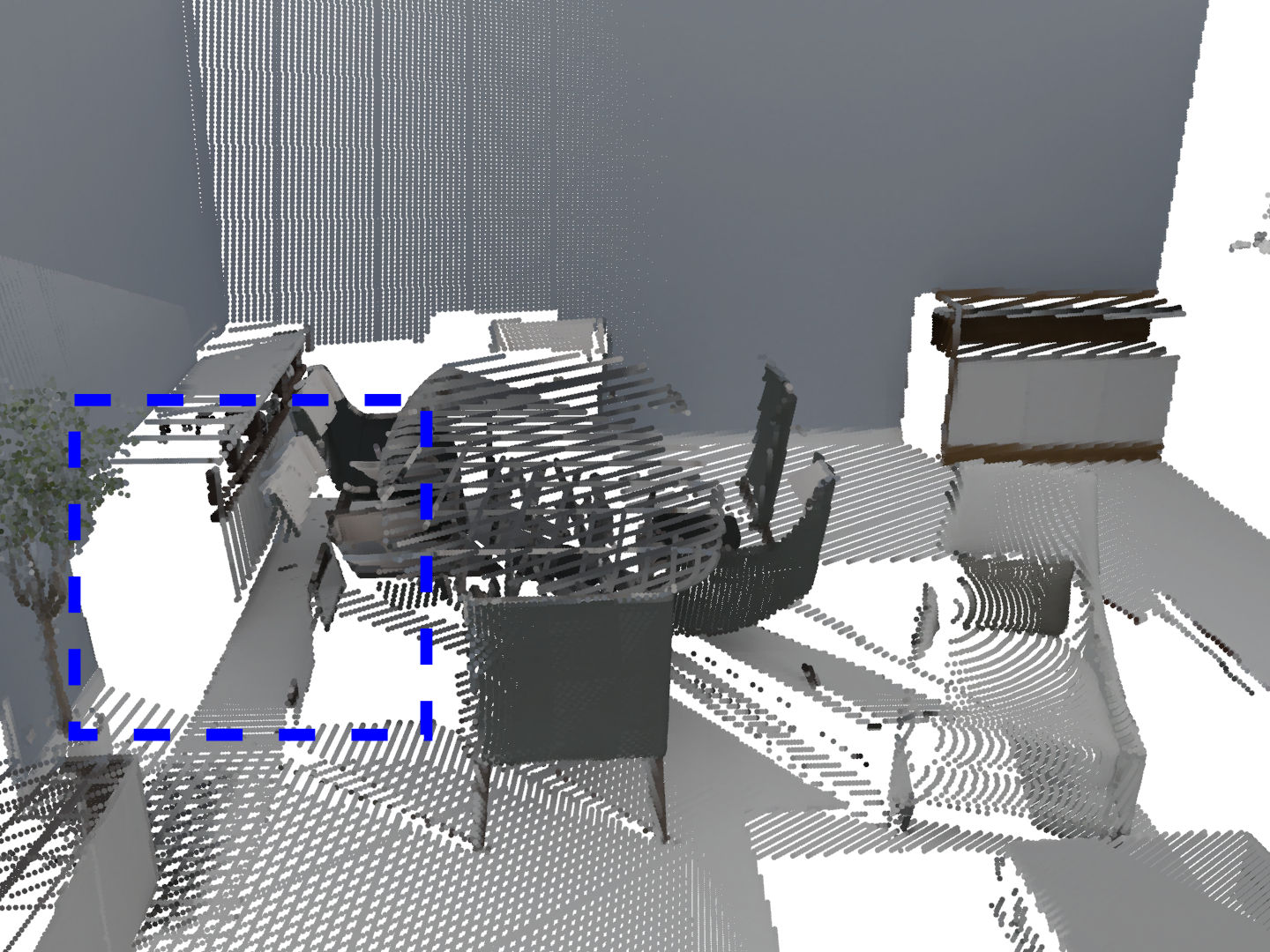}
& \includegraphics[width=0.225\linewidth]{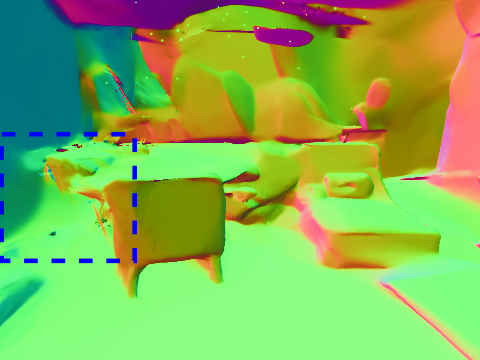}
& \includegraphics[width=0.225\linewidth]{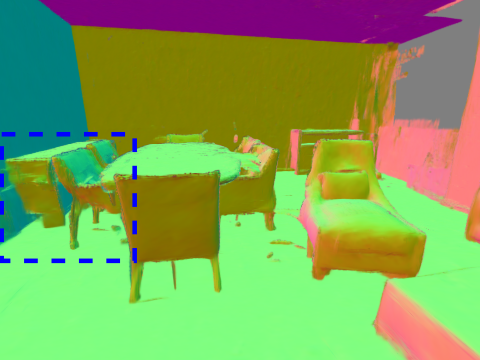}
& \includegraphics[width=0.225\linewidth]{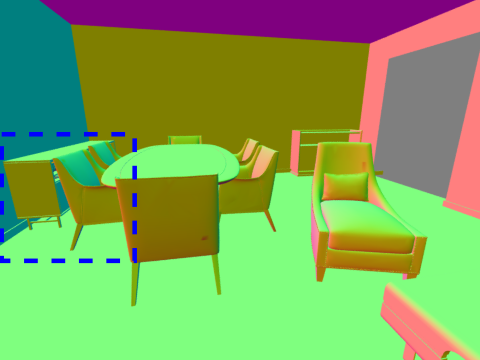}
\\

& \includegraphics[width=0.225\linewidth]{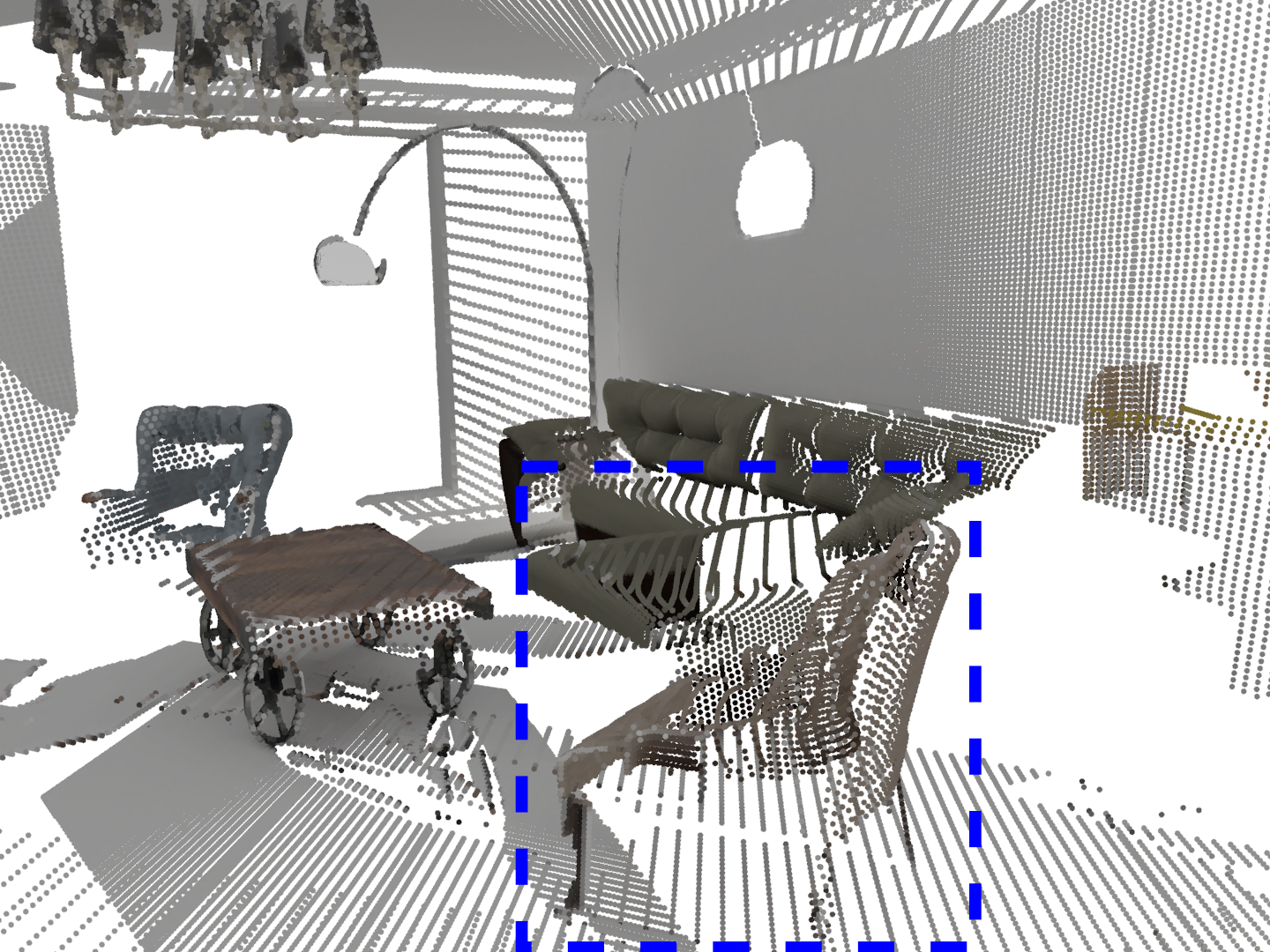}
& \includegraphics[width=0.225\linewidth]{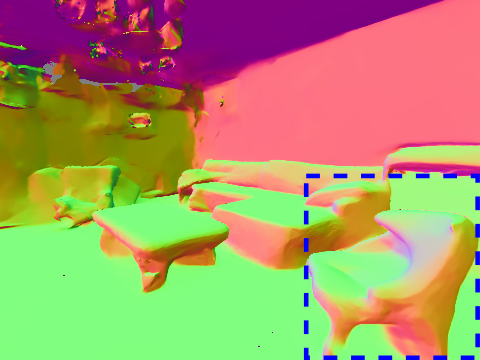}
& \includegraphics[width=0.225\linewidth]{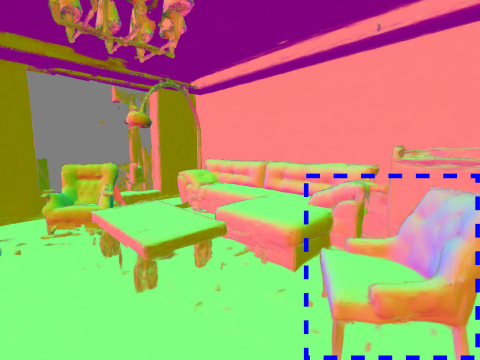}
& \includegraphics[width=0.225\linewidth]{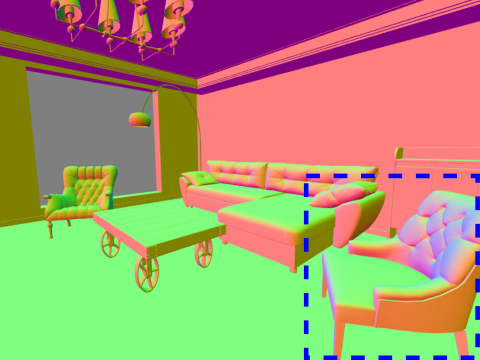}
\\

\multirow{2}{*}[1.2em]{
  \rotatebox{90}{ScanNet++}
}
& \includegraphics[width=0.225\linewidth]{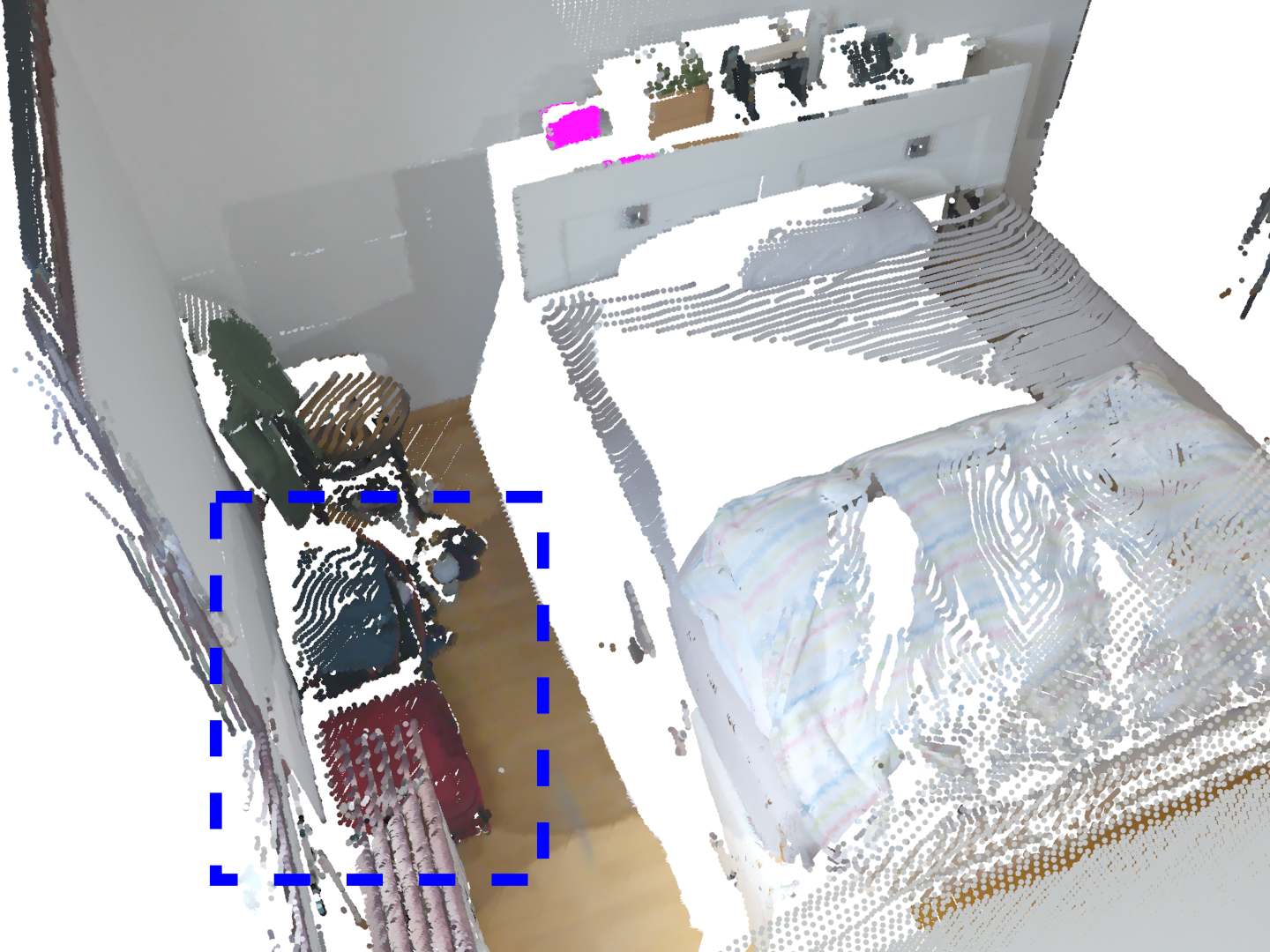}
& \includegraphics[width=0.225\linewidth]{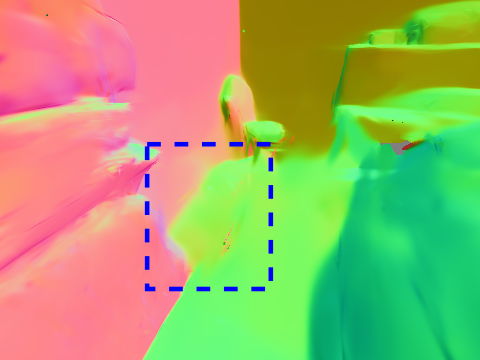}
& \includegraphics[width=0.225\linewidth]{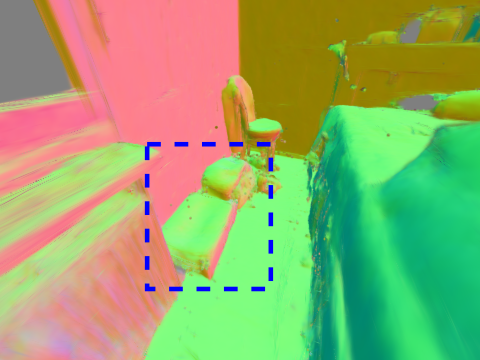}
& \includegraphics[width=0.225\linewidth]{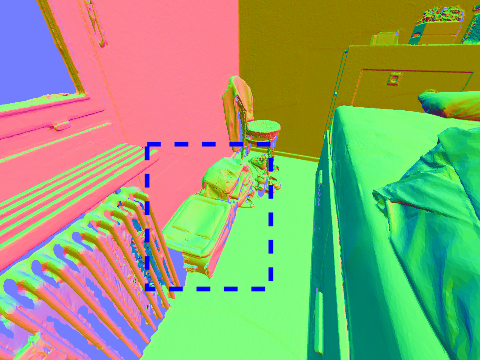}
\\

& \includegraphics[width=0.225\linewidth]{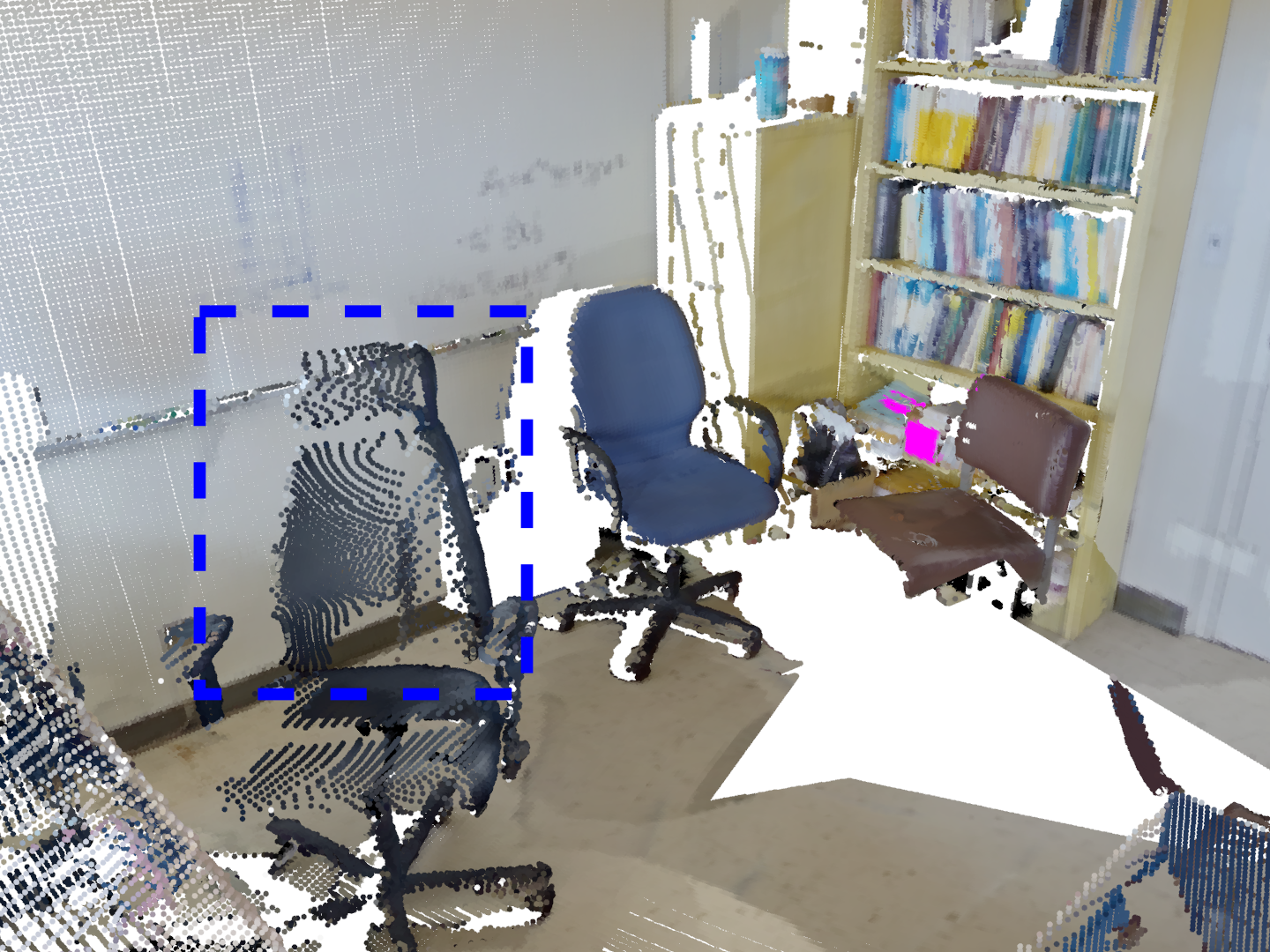}
& \includegraphics[width=0.225\linewidth]{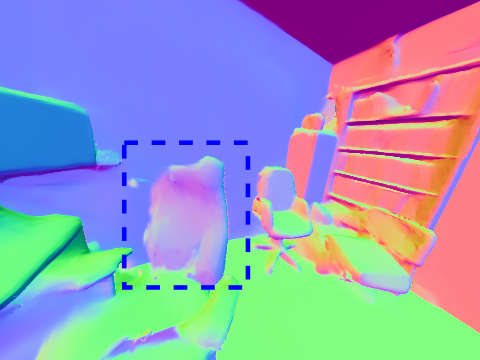}
& \includegraphics[width=0.225\linewidth]{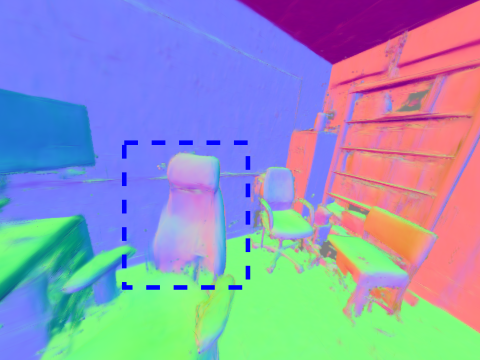}
& \includegraphics[width=0.225\linewidth]{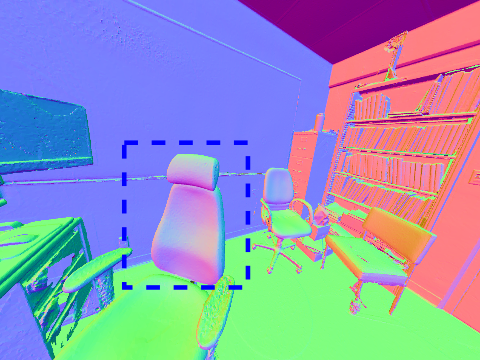}

\end{tabular*}
\caption{Qualitative comparison of surface normals rendered from reconstructions.} 
\label{fig:rendered_normal}
\end{center}
\end{figure}
\begin{table}[!t]
\footnotesize
\centering
\caption{Quantitative results on the 3D-FRONT dataset when using estimated camera poses and depth maps from VGGT.}
\begin{tabular}{l c c c c @{\hspace{1.5em}} c c c @{\hspace{1.5em}} c}
\toprule
& \multicolumn{4}{c@{\hspace{1.5em}}}{Geometry} & \multicolumn{3}{c@{\hspace{1.5em}}}{Appearance} \\
\cmidrule(r{1.5em}){2-5} \cmidrule(r{1.5em}){6-8} 
& CD $\downarrow$ & P-OCD $\downarrow$ & M-OCD $\downarrow$ & L1 $\downarrow$ & PSNR $\uparrow$ & SSIM $\uparrow$ & LPIPS $\downarrow$ \\
\midrule
GenRC \cite{li2024genrc} & 0.2841 & 0.0128 & 0.0841 & 0.5252 & 15.06 & 0.6885 & 0.4787 \\ 
ViewCrafter \cite{yu2025viewcrafter} & * & * & * & * & 15.52 & \textbf{0.6886} & \textbf{0.4165} \\ 
InvisiSplat (Ours) & \textbf{0.0451} & \textbf{0.0003} & \textbf{0.0158} & \textbf{0.2958} & \textbf{16.06} & 0.6572 & 0.5218 \\
\bottomrule
\end{tabular}
\label{tab:vggt_threedfront}
\end{table}

\subsection{Geometry}
As our method leverages 2DGS \cite{huang20242d}, we can also render surface normals from our representation. In Fig.~\ref{fig:rendered_normal}, we qualitatively compare our reconstructed surface normals to the reconstructed surface normals of G4Splat, which also uses 2DGS. G4Splat can only complete surfaces with simple geometry such as walls and floors, while failing to produce plausible surfaces on more complicated geometry such as the missing parts of the chair and storage cabinet in row 1 of Fig.~\ref{fig:rendered_normal}. Moreover, their method struggles to preserve surface geometry that was observed in the partial scan, such as the suitcases in row 3 of Fig.~\ref{fig:rendered_normal}. Compared to G4Splat, our method does a better job at preserving the observed surface geometry while producing plausible surface geometry in regions that are missing, even for more complicated objects such as chairs.

\subsection{Completion from VGGT reconstructions}
In Table~\ref{tab:vggt_threedfront}, we present a comparison of methods when only RGB images are available and the depth maps and camera poses are estimated by VGGT \cite{wang2025vggt}. Even with noisy reconstructed inputs, our method still obtains better geometry completion than GenRC. Moreover, our method achieves the highest PSNR. We note that imperfections in VGGT reconstructions can lead to a singular surface getting represented as multiple surfaces due to backprojection misalignments across views. Our method has not been trained on such data to correct these surface misalignments, which leads to an overall degradation in geometry and appearance quality.

\subsection{Ablations}


\paragraph{Classifier Free Guidance (CFG) scale}
In Table~\ref{tab:guidance_scale_ablation}, we present an ablation on our choice of classifier free guidance scale used by our point flow model for each dataset. For 3D-FRONT, we observe that a guidance scale of $4.0$ leads to the best overall performance across geometry, appearance, and consistency. However, on real scans from ScanNet++, we find that a lower guidance scale of $2.0$ offers the best performance across all metrics.

\paragraph{Anchor sampling} In Table~\ref{tab:overlap_ablations}, we explore how the choice of voxel size in our anchor sampling impacts the performance of scene completion. We observe that using larger voxel sizes (e.g., $1.5$ or $2.0$) leads to low performance on our metrics. Using larger voxel sizes for grid subsampling increases the space between sampled anchor points, which can lead to gaps between generated scene chunks where no new geometry is completed. Alternatively, when a voxel size of $1.0$ is used for grid subsampling, scene chunks are guaranteed to either have some overlap between each other or have zero overlap but be touching each other (i.e., no gap between scene chunks).

\begin{figure}[!t]
\centering
\setlength{\tabcolsep}{2pt}
\renewcommand{\arraystretch}{0.8}  
\begin{tabular}{c c c}

Rendered RGB & Rendered Depth & Rendered Normals \\

\includegraphics[width=0.225\linewidth]{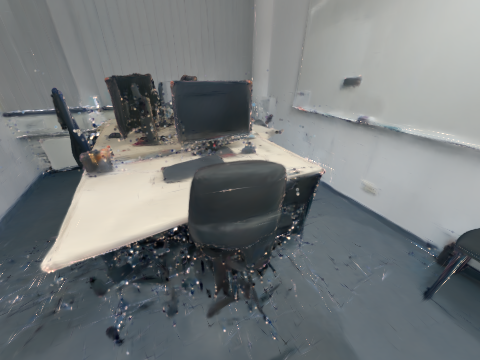}
& \includegraphics[width=0.225\linewidth]{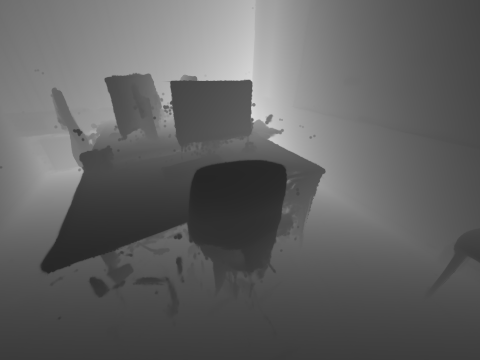}
& \includegraphics[width=0.225\linewidth]{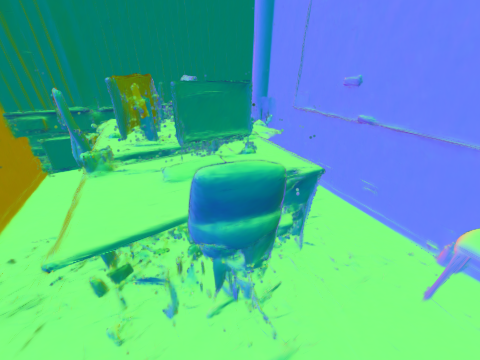}
\\

\includegraphics[width=0.225\linewidth]{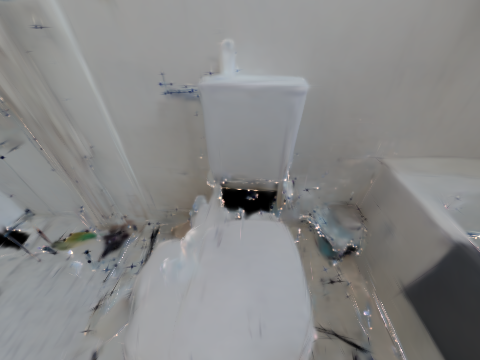}
& \includegraphics[width=0.225\linewidth]{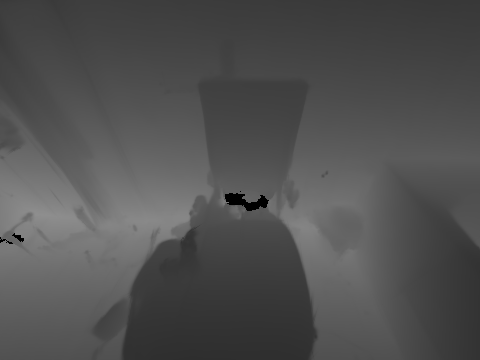}
& \includegraphics[width=0.225\linewidth]{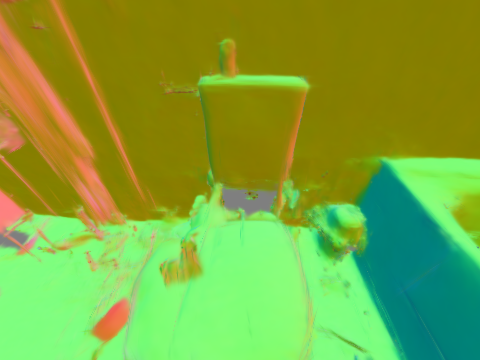}

\end{tabular}
\caption{Example failure cases of our method.} 
\label{fig:failure_cases}
\end{figure}

\paragraph{Failure Cases} In Fig.~\ref{fig:failure_cases}, we present some failure cases of our method. We observe that our method sometimes fails on objects that have complicated geometry but are not commonly seen in our dataset (e.g., office chair with swivel base or a toilet). This can either lead to noisy and incomplete structures such as in the office chair in row 1 or can lead to noisy surface artifacts that extend out past the object boundaries such as in the toilet case in row 2.

\begin{table}
\scriptsize
\centering
\caption{Choice of guidance scale parameter for point flow model.}
\begin{tabular}{l c @{\hspace{1.5em}} c c c c @{\hspace{1.5em}} c c c @{\hspace{1.5em}} c}
\toprule
& & \multicolumn{4}{c@{\hspace{1.5em}}}{Geometry} & \multicolumn{3}{c@{\hspace{1.5em}}}{Appearance} & Consistency \\
\cmidrule(r{1.5em}){3-6} \cmidrule(r{1.5em}){7-9}  \cmidrule(r){10-10}
& Guidance & CD $\downarrow$ & P-OCD $\downarrow$ & M-OCD $\downarrow$ & L1 $\downarrow$ & PSNR $\uparrow$ & SSIM $\uparrow$ & LPIPS $\downarrow$ & MEt3R $\downarrow$ \\
\midrule
\multirow{4}{*}{3D-FRONT}
& 1.0 & 0.0451 & 0.0004 & 0.0390 & 0.1549 & 17.00 & 0.6625 & 0.4803 & 0.5298 \\ 
& 2.0 & \textbf{0.0404} & \textbf{0.0003} & 0.0341 & 0.1014 &  18.37 & 0.7362 & 0.3785 & 0.5073 \\ 
& 4.0 & 0.0408 & \textbf{0.0003} & \textbf{0.0338} & \textbf{0.0931} & \textbf{19.05} & \textbf{0.7505} & \textbf{0.3581} & \textbf{0.5007} \\
& 6.0 & 0.0426 & \textbf{0.0003} & 0.0346 & 0.0978 & 18.75 & 0.7433 & 0.3768 & 0.5077 \\ 
\midrule
\multirow{4}{*}{ScanNet++}
& 1.0 & 0.0105 & \textbf{0.0002} & \textbf{0.0090} & 0.0791 & \textbf{16.90} & 0.6504 & 0.4396 & 0.5100 \\ 
& 2.0  & \textbf{0.0089} & \textbf{0.0002} & \textbf{0.0090} & \textbf{0.0544} & 16.82 & \textbf{0.6931} & \textbf{0.3696} & \textbf{0.4959} \\ 
& 4.0 & 0.0099 & \textbf{0.0002} & 0.0095 & 0.0580 & 16.39 & 0.6816 & 0.3856 & 0.5043 \\
& 6.0 & 0.0107 & \textbf{0.0002} & 0.0102 & 0.0630 & 15.94 & 0.6554 & 0.4177 & 0.5167 \\ 
\bottomrule
\end{tabular}
\label{tab:guidance_scale_ablation}
\end{table}
\begin{table}[!t]
\footnotesize
\centering
\caption{Choice of voxel size (in meters) for grid subsampling of anchor points.}
\begin{tabular}{c @{\hspace{1.5em}} c c c c @{\hspace{1.5em}} c c c @{\hspace{1.5em}} c}
\toprule
 & \multicolumn{4}{c@{\hspace{1.5em}}}{Geometry} & \multicolumn{3}{c@{\hspace{1.5em}}}{Appearance} & Consistency \\
\cmidrule(r{1.5em}){2-5} \cmidrule(r{1.5em}){6-8}  \cmidrule(r){9-9}
Voxel Size (in m) & CD $\downarrow$ & P-OCD $\downarrow$ & M-OCD $\downarrow$ & L1 $\downarrow$ & PSNR $\uparrow$ & SSIM $\uparrow$ & LPIPS $\downarrow$ & MEt3R $\downarrow$ \\
\midrule
$1.0$ & \textbf{0.0408} & \textbf{0.0003} & \textbf{0.0338} & \textbf{0.0931} & \textbf{19.05} & \textbf{0.7505} & \textbf{0.3581} & \textbf{0.5007} \\
$1.5$ & 0.0492 & 0.0008 & 0.0439 &  0.1198 & 16.73 & 0.7285 & 0.3677 & 0.5069 \\
$2.0$ & 0.0714 & 0.0139 & 0.0712 & 0.5138 & 10.44 & 0.5394 & 0.4622 & 0.5251 \\
\bottomrule
\end{tabular}
\label{tab:overlap_ablations}
\end{table}


\newpage

\end{document}